\documentclass[letterpaper, 10 pt, journal, twoside]{IEEEtran}
\IEEEoverridecommandlockouts

\IEEEoverridecommandlockouts %

\usepackage{graphicx} %
\usepackage{tikz}
\usepackage{pgfplots}
\pgfplotsset{compat=1.18}
\usetikzlibrary{pgfplots.statistics}
\usepackage{float}
\usepackage{amsmath}
\usepackage{soul}
\usepackage{xcolor}
\usepackage{soul,xcolor}
\usepackage{multirow}       %
\usepackage{makecell}       %
\usepackage[table]{xcolor}  %
\usepackage{pifont}         %
\newcommand{\cmark}{\ding{51}}
\newcommand{\xmark}{\ding{55}}
\usepackage{amssymb}
\usepackage[table]{xcolor}
\usepackage{multirow}
\usepackage{algorithm}
\usepackage[hidelinks,bookmarks=false]{hyperref}
\usepackage{algpseudocode}
\usepackage{array} 
\usepackage{soul}
\sethlcolor{red!30} 

\usepackage{booktabs,array} %
\renewcommand{\arraystretch}{1.2} %
\usepackage{xcolor}
\usetikzlibrary{positioning} %

\usepackage{bm}
\usepackage{pgfplotstable} 
\usepackage{pgfplots}
\usepackage{amssymb}
\usepgfplotslibrary{statistics}
\usetikzlibrary{positioning}
\usetikzlibrary{calc}
\usetikzlibrary{fit}
\usepackage{enumitem}
\pgfplotsset{compat=1.18} 
\usetikzlibrary{shapes}
\definecolor{mygreen}{RGB}{0,177,0}
\definecolor{myred}{RGB}{177,76,34}
\definecolor{myblue}{RGB}{34,76,255}
\usepackage{comment}
\usepackage[acronym]{glossaries}
\usetikzlibrary{patterns}

\usepackage{tikz}
\usetikzlibrary{shapes,arrows,positioning,calc,fit}
\usepackage{tikz}
\usepackage{tikz-3dplot}
\usepackage[normalem]{ulem}
\usepackage[most]{tcolorbox}
\definecolor{highlightblue}{RGB}{215, 218, 255}

\usepackage{etoolbox}
\newtoggle{showhighlightboxes}
\toggletrue{showhighlightboxes} %
\NewDocumentEnvironment{myhighlightbox}{+b}{%
    \iftoggle{showhighlightboxes}{%
        \par\medskip
        \begin{tcolorbox}[
            enhanced,
            colback=highlightblue, 
            colframe=highlightblue, 
            sharp corners, 
            boxrule=0pt,            
            width=\columnwidth,
            left=0mm, right=0mm, top=0mm, bottom=0mm,
            before skip=0pt,
            after skip=0pt
        ]
            #1
        \end{tcolorbox}
        \par\medskip
    }{%
    }%
}{\ignorespacesafterend}

\tikzset{
    robot/.style={circle, draw=blue!80, fill=blue!10, thick, inner sep=0pt, minimum size=8mm},
    task/.style={rectangle, draw=purple!80, fill=purple!10, thick, rounded corners, inner sep=0pt, minimum size=8mm},
    assign/.style={->, thick, >=stealth, gray!80, dashed}
}

\tcbset{on line, sharp corners, boxsep=1pt, left=1pt, right=1pt, colback=white}
\makeglossaries
\newacronym{gbp}{GBP}{Gaussian Belief Propagation}
\newacronym{pe}{PE}{pursuit–evasion}
\newacronym{mrta}{MRTA}{multi-robot task allocation}
\newacronym{ga}{GA}{Genetic Algorithm}
\newacronym{pdaga}{PDAGA}{Parallel Dual Adaptive Genetic Algorithm}
\newacronym{rl}{RL}{Reinforcement Learning}
\newacronym{MRPD}{MRPD}{Multi-Robot Pickup and Delivery}
\newacronym{ate}{ATE}{Absolute Trajectory Error}
\newacronym{mapd}{MAPD}{Multi-Agent Pickup and Delivery}
\newacronym{PDP}{PDP}{Pickup and Delivery Problem}
\newacronym{MRS}{MRS}{Multi-robot systems}
\usepackage{tcolorbox}
\usepackage{titlesec}
\usepackage{placeins}
\titlespacing*{\section}
{0pt}{*1.0}{*0.8}

\titlespacing*{\subsection}
{0pt}{*0.8}{*0.5}
\tcbset{on line, sharp corners, boxsep=1pt, left=2pt, right=2pt}

\newtcbox{\bestdist}{
  colback=blue!15,
  colframe=blue!70!black,
  boxrule=0.4pt,
}

\newtcbox{\bestoverall}{
  colback=green!15,
  colframe=green!70!black,
  boxrule=0.4pt,
}

\usepackage[table]{xcolor}
\usepackage[normalem]{ulem}
\usepackage{comment}

\newif\ifshowchanges
\showchangesfalse

\ifshowchanges

  \newcommand{\remtext}[1]{\textcolor{red}{}}

  \newenvironment{addblock}
    {\par\begingroup\color{black}}
    {\par\endgroup}

\else

  \newcommand{\remtext}[1]{}

  \excludecomment{remblock}

\fi

\newif\ifshowauthorcomments
\showauthorcommentsfalse

\ifshowauthorcomments

  \newcommand{\sjj}[1]{{\color{magenta}MA:#1} }
  \newcommand{\ssg}[1]{{\color{cyan}SS:#1} }

\else

  \newcommand{\sjj}[1]{}
  \newcommand{\ssg}[1]{}  

\fi

\title{\Large \textbf{G}aussian \textbf{B}elief \textbf{P}ropagation-based \textbf{T}ask \textbf{A}llocation (\textbf{GBPTA})%
}

\begin{document}
\author{Messiah Abolfazli Esfahani\textsuperscript{1}, %
        Ayşe Başar\textsuperscript{2},  
        and Sajad Saeedi\textsuperscript{3}
\thanks{
\hspace*{-1em}\textsuperscript{1}
Toronto Metropolitan University, 
mabolfazli@torontomu.ca\newline
\textsuperscript{2}
Kadir Has University, 
ayse.basar@khas.edu.tr\newline
\textsuperscript{3}
University College London
s.saeedi@ucl.ac.uk\newline
}}
\maketitle

\begin{abstract}
Multi-robot systems rely on efficient task allocation to operate in dynamic applications such as autonomous transportation and delivery. However, coordinating multiple robots in real-world environments is challenging when ground-truth state information is unavailable. Such environments require fully distributed methods capable of reasoning probabilistically under noisy observations and uncertainty.

In this paper, we propose GBPTA, a fully distributed framework for multi-robot task allocation (TA) using Gaussian Belief Propagation (GBP). It solves the one-to-one assignment problem through an end-to-end factor graph where all stages are represented as differentiable factors.
The proposed framework is applied to two scenarios: multi-robot pursuit-evasion and package pickup and delivery. GBPTA can operate in different environments and under varying communication radii. 
Moreover, GBPTA handles task allocation with multiple criteria (e.g., distance, payload capacity, and energy).
Across simulations and hardware experiments, GBPTA achieves near-optimal task assignments, reducing total travel distance by 23.95\% over the distributed Hungarian method and makespan by 63.5\% over DANCeRS.

\end{abstract}

\section{Introduction}
\gls{MRS} are vital for applications such as search and rescue~\cite{yang2023large} and package delivery~\cite{hooks2020alphred}, requiring efficient collaboration to solve complex and coordinated tasks. Unlike single-agent systems, \gls{MRS} must manage coordinated decision-making, communication constraints, and inter-robot dependencies in dynamic and uncertain environments~\cite{choudhury2022dynamic}. 

While centralized and decentralized coordination methods exist, fully distributed approaches offer scalability and resilience to single-point failures~\cite{chen2024scalable}. However, current distributed task allocation methods often struggle with uncertainty. %
Further, in evolving environments, robots must jointly estimate task dynamics and plan feasible trajectories, motivating a unified framework that integrates these components into the allocation process.

This paper introduces GBPTA, a fully distributed multi-robot task allocation framework based on \gls{gbp} for solving one-to-one task assignment. 
While \gls{gbp} provides a scalable and uncertainty-aware mechanism for distributed inference~\cite{futuremapping2}, existing \gls{gbp}-based methods either address spatial exploration and consensus without strict one-to-one guarantees or rely on external structures and occupancy heuristics~\cite{patwardhan2026dancers, patwardhan2024exploration}. In contrast, GBPTA formulates the complete assignment problem as an end-to-end differentiable factor graph, incorporating nonlinear soft-assignment factors for task utility, regret, and mutual exclusion alongside state estimation and motion planning.

Our key contributions include:
1) Formulating one-to-one task assignment within a continuous and end-to-end differentiable \gls{gbp} factor graph without external discrete solvers or spatial partitioning heuristics.
2) Coupling task allocation with state estimation and collision-free trajectory planning inside a unified factor graph framework.
3) Demonstrating generalizability across diverse multi-robot domains, specifically \gls{pe} and \gls{MRPD} problems.
4) Validating scalability, noise resilience, and reduced travel distance and makespan over distributed baselines in both large-scale simulations and physical robot experiments.

The paper is organized as follows: Sec.~\ref{sec:re} reviews related work, Sec.~\ref{sec:ps} defines the problem, Sec.~\ref{sec:proposedmethod} and \ref{sec:appliedproblems} detail the framework and its applications, and Sec.~\ref{sec:results} and \ref{sec:conclusion} present results and conclusions.

\section{Related Works}\label{sec:re}

Effective coordination is essential when deploying \gls{MRS} in complex environments. Multi-robot coordination typically relies on centralized, decentralized, or distributed architectures to manage task allocation and communication~\cite{feng2020overview}. Centralized methods, such as the Hungarian algorithm~\cite{kuhn1955hungarian}, PDAGA~\cite{lu2024parallel}, Hybrid SUSD~\cite{chen2023hybrid}, MRMTA~\cite{osooli2023multi}, and Sequential Greedy~\cite{suresh2024greedy}, often face scalability bottlenecks and single-point-of-failure vulnerabilities. In contrast, distributed approaches partition computation across robots to improve scalability and fault tolerance. 
Notable distributed methods are: Distributed Hungarian algorithms, which parallelize assignment logic~\cite{chopra2017distributed}; Consensus-Based Bundle Algorithm (CBBA), which employs market-based task selection paired with consensus protocols for conflict resolution~\cite{choi2009consensus}; and ADMM-based optimization, which decomposes global objectives into parallel subproblems coordinated via shared variables~\cite{neal2011distributed}.

\gls{MRPD} and \gls{pe} are core application domains for \gls{MRS}, requiring efficient allocation alongside collision-free navigation. Recent \gls{MRPD} works address these challenges through shelf-rearrangement planning (DD-MAPD)~\cite{li2023double}, distributed resource allocation for routing~\cite{camisa2022multi}, and marginal-cost auction algorithms (MAA)~\cite{bai2022group}. Further, graph-based and adaptive strategies have been explored~\cite{chen2023hybrid}, while learning-based approaches such as GATAR~\cite{peng2024graph} utilize distributed graph neural networks for decentralized coordination. Similarly, \gls{pe} coordination has been extensively studied across classical geometric, game-theoretic, and distributed control formulations~\cite{chung2011search}

\gls{gbp} offers a principled framework for distributed probabilistic inference over bipartite factor graphs representing unknown variables and constraints~\cite{futuremapping2}. Through iterative message passing, \gls{gbp} updates variable beliefs where each Gaussian factor takes the form:
\begin{equation}
f(x; z) \propto \exp\left( -\frac{1}{2} (z - h(x))^\top \Omega_s (z - h(x)) \right),
\label{gaussian}
\end{equation}
where $z$ is the observation, $h(x)$ is the measurement function, and $\Omega_s = \Sigma^{-1}$ is the information matrix weighting residuals by measurement uncertainty $\Sigma$. While foundational belief propagation methods solve discrete bipartite matching via max-product or sum-product message passing~\cite{bayati2008max, huang2007loopy}, they operate on discrete graphs without continuous motion or sensor noise modeling. In contrast, recent \gls{gbp} methods address continuous variables in localization~\cite{murai2023robot}, exploration~\cite{patwardhan2024exploration}, and path planning~\cite{patwardhan2022distributing}. 
DANCeRS~\cite{patwardhan2026dancers} performs distributed task allocation via swarm consensus, occupancy weighting, and external spatial search structures, but does not enforce strict one-to-one task assignment. GBPTA bridges this gap by encoding exact one-to-one assignment constraints directly into a continuous  end-to-end differentiable \gls{gbp} factor graph coupled with state estimation and trajectory planning.

\section{Problem Statement}\label{sec:ps}
In this section, the problem statement for \gls{mrta} is presented. 

We consider a \gls{mrta} problem consisting of a set of $N_p$ robots and a set of $N_q$ tasks, where $N_p \neq N_q$ represents an unbalanced assignment scenario. 
\begin{myhighlightbox}
\begin{tcolorbox}[
    colback=highlightblue, 
    colframe=highlightblue, 
    sharp corners, 
    width=\columnwidth,
    boxrule=0pt
]
    An example for 2 robots and 3 tasks:
    \begin{center}
    \begin{tikzpicture}[node distance=2.5cm and 4cm]
        \node (Rp) [text=blue!80] at (0, 1.5) {Set of Robots ($N_p=2$)};
        \node[robot] (R1) [below=.8cm of Rp, xshift=-1cm] {R1};
        \node[robot] (R2) [below=1.8cm of Rp, xshift=-1cm] {R2};

        \node (Tq) [text=purple!80] at (4.5, 1.5) { Set of Tasks ($N_q=3$)};
        \node[task] (T1) [below=1.5cm of Tq, yshift=1.2cm] {T1};
        \node[task] (T2) [below=1.5cm of Tq] {T2};
        \node[task] (T3) [below=1.5cm of Tq, yshift=-1.2cm] {T3};
        
        \draw[assign] (R1) -- (T1);
        \draw[assign] (R1) -- (T2);
        \draw[assign] (R1) -- (T3);
        
        \draw[assign] (R2) -- (T1);
        \draw[assign] (R2) -- (T2);
        \draw[assign] (R2) -- (T3);

    \end{tikzpicture}
    \end{center}
\end{tcolorbox}
\end{myhighlightbox}
\noindent 
The state of each task is represented by a vector of horizontally concatenated scalar values comprising relevant attributes; for example, the distance between each robot and the task, the package weight in \gls{MRPD} scenarios, or the robots' remaining energy.
These values form the cost vector $\mathbf{c}^i_t$ shown in Eq.~\eqref{eq:state_task}.
\begin{equation}
\mathbf{c}^{i}_{t} = [c^{i1}_{t}, \dots, c^{iN_q}_{t}]^\top, 
\, \mathbf{c}^i_t \in \mathbb{R}^{N_q \times 1}, 
\, i \in \mathbb{N}, \; i \geq 1,
\label{eq:state_task}
\end{equation}
\noindent where scalar $c^{ij}_t$ denotes the state of task $j$ with respect to robot $i$ at time $t$. 
\begin{myhighlightbox}
    {Example: Cost Vectors for Robots $i=1$ and $i=2$ ($N_q=3$ tasks)}
    
    In this scenario, each robot evaluates its specific relationship to the three tasks (e.g., distance).
    
    \begin{minipage}[t]{0.45\textwidth}
        {Robot 1 ($i=1$):}
        \begin{itemize}
            \item $c^{11}_t$ (Task 1): 5.2 m
            \item $c^{12}_t$ (Task 2): 12.0 m
            \item $c^{13}_t$ (Task 3): 3.5 m
        \end{itemize}
        $$\mathbf{c}^{1}_{t} = \begin{bmatrix} 5.2 \\ 12.0 \\ 3.5 \end{bmatrix}$$
    \end{minipage}
    \hfill
    \begin{minipage}[t]{0.45\textwidth}
        {Robot 2 ($i=2$):}
        \begin{itemize}
            \item $c^{21}_t$ (Task 1): 8.4 m
            \item $c^{22}_t$ (Task 2): 2.1 m
            \item $c^{23}_t$ (Task 3): 10.9 m
        \end{itemize}
        $$\mathbf{c}^{2}_{t} = \begin{bmatrix} 8.4 \\ 2.1 \\ 10.9 \end{bmatrix}$$
    \end{minipage}
    
    Each vector $\mathbf{c}^i_t \in \mathbb{R}^{3 \times 1}$ captures the unique costs from that robot's perspective.
\end{myhighlightbox}
\noindent 
Assume, $s^{ij}_t \in \{0,1\}$ is a binary variable indicating whether the $j^{\text{th}}$ task is selected by $i^{\text{th}}$ robot at time $t$, and $\mathbf{s}^{i}_{t}$ is a vector of such binary variables representing the task selection status of robot $i$ across all tasks, at time $t$:
\begin{equation}
\mathbf{s}^{i}_{t} = [s^{i1}_{t}, \dots, s^{iN_{q}}_{t}]^\top, 
\, \mathbf{s}^i_t \in \mathbb{R}^{N_q \times 1},
\, i \in \mathbb{N}, \; i \geq 1.
\end{equation}
\begin{myhighlightbox}
    {Example: Selection Vectors for Robots $i=1$ and $i=2$ ($N_q=3$ tasks)}
    
    Suppose at time $t$, Robot 1 is assigned to Task 3, and Robot 2 is assigned to Task 2.
    
    \begin{minipage}[t]{0.45\textwidth}
        {Robot 1 ($i=1$):}
        \begin{itemize}
            \item $s^{11}_t = 0$ %
            \item $s^{12}_t = 0$ %
            \item $s^{13}_t = 1$ %
        \end{itemize}
        $$\mathbf{s}^{1}_{t} = \begin{bmatrix} 0 \\ 0 \\ 1 \end{bmatrix}$$
    \end{minipage}
    \hfill
    \begin{minipage}[t]{0.45\textwidth}
        {Robot 2 ($i=2$):}
        \begin{itemize}
            \item $s^{21}_t = 0$ %
            \item $s^{22}_t = 1$ %
            \item $s^{23}_t = 0$ %
        \end{itemize}
        $$\mathbf{s}^{2}_{t} = \begin{bmatrix} 0 \\ 1 \\ 0 \end{bmatrix}$$
    \end{minipage}
    
    Here, each $\mathbf{s}^i_t$ is a one-hot vector if a robot can only select one task at a time.
\end{myhighlightbox}
\noindent 
While the final assignment is discrete, we define a continuous assignment belief vector $\mathbf{a}^i_t \in [0, 1]^{N_q \times 1}$ for each robot $i$. Each element $a^{ik}_t$ represents the current estimated probability or preference of robot $i$ being assigned to task $k$. The relationship between this continuous belief and the discrete assignment $s^{ij}_t$ is governed by a selection threshold $\tau$:
\begin{equation}
s^{ij}_t = 1 \quad \text{if} \quad a^{ij}_t > \tau.
\label{eq:belief_to_selection}
\end{equation}
\begin{myhighlightbox}
    {Example: Mapping Belief $\mathbf{a}^1_t$ to Selection $\mathbf{s}^1_t$ with $\tau = 0.5$}    
    
    \begin{minipage}[t]{0.45\textwidth}
        {Belief Vector $\mathbf{a}^1_t$:}
        \begin{itemize}
            \item $a^{11}_t = 0.12$ %
            \item $a^{12}_t = 0.38$ %
            \item $a^{13}_t = 0.89$ %
        \end{itemize}
        $$\mathbf{a}^{1}_{t} = \begin{bmatrix} 0.12 \\ 0.38 \\ 0.89 \end{bmatrix}$$
    \end{minipage}
    \hfill
    \begin{minipage}[t]{0.45\textwidth}
        {Resulting Selection $\mathbf{s}^1_t$:}
        \begin{itemize}
            \item $s^{11}_t = 0$ %
            \item $s^{12}_t = 0$ %
            \item $s^{13}_t = 1$ %
        \end{itemize}
        $$\mathbf{s}^{1}_{t} = \begin{bmatrix} 0 \\ 0 \\ 1 \end{bmatrix}$$
    \end{minipage}
    
    This ensures that the continuous optimization for Task 3 has reached a high enough confidence to trigger a discrete assignment.
\end{myhighlightbox}
\noindent 
This formulation solves the assignment problem via optimization while ensuring  multi-robot coordination. The objective is to allocate tasks to robots such that the total execution cost is minimized, formulated as an optimization problem:

\begin{equation}
\begin{aligned}
\min_{\mathbf{s}^{i}_t} \quad & \sum_{i=1}^{N_p} (\mathbf{c}^{i}_{t})^\top \mathbf{s}^{i}_{t} \\
\text{s.t.} \quad & \sum_{j=1}^{N_q} s^{ij}_{t} \leq 1, \quad \forall i \in \{1, \dots, N_p\} \\
& \sum_{i=1}^{N_p} s^{ij}_{t} \leq 1, \quad \forall j \in \{1, \dots, N_q\} \\
& s^{ij}_t \in \{0, 1\}
\end{aligned}
\label{eq:optimization}
\end{equation}
The inequalities in Eq.~\eqref{eq:optimization} account for unbalanced scenarios where the number of robots $N_p$ and tasks $N_q$ differ, thereby accommodating idle robots or unassigned tasks. These constraints enforce a partial matching between the two sets, ensuring that each task is allocated to at most one robot and each robot is assigned no more than a single task at time $t$.
\renewcommand{\arraystretch}{1}  
\begin{myhighlightbox}
    {Example: Objective and Constraints for $N_p=2$ and $N_q=3$}
    
    Using the costs and selections from previous examples:
    
    \begin{minipage}[t]{0.48\textwidth}
        {Robot 1 ($i=1$):}
        $$\mathbf{c}^1_t = \begin{bmatrix} 5.2 \\ 12.0 \\ 3.5 \end{bmatrix}, \mathbf{s}^1_t = \begin{bmatrix} 0 \\ 0 \\ 1 \end{bmatrix}$$
        Cost contribution: $3.5$
    \end{minipage}
    \hfill
    \begin{minipage}[t]{0.48\textwidth}
        {Robot 2 ($i=2$):}
        $$\mathbf{c}^2_t = \begin{bmatrix} 8.4 \\ 2.1 \\ 10.9 \end{bmatrix}, \mathbf{s}^2_t = \begin{bmatrix} 0 \\ 1 \\ 0 \end{bmatrix}$$
        Cost contribution: $2.1$
    \end{minipage}
    
    \vspace{0.4cm}
    {1. Total Cost Calculation:}
    $$\text{Total Cost} = (\mathbf{c}^1_t)^\top \mathbf{s}^1_t + (\mathbf{c}^2_t)^\top \mathbf{s}^2_t = 3.5 + 2.1 = {5.6}$$
    
    {2. Constraint Check:}
    \begin{itemize}
        \item {Robot 1:} $\sum s^{1j} = 1 \leq 1$ (Assigned to Task3) \checkmark
        \item {Robot 2:} $\sum s^{2j} = 1 \leq 1$ (Assigned to Task2) \checkmark
        \item {Tasks:} Task1 is unassigned ($\sum s^{i1} = 0 \leq 1$),\\ Task2/Task3 each have one robot. \checkmark
    \end{itemize}
\end{myhighlightbox}
\noindent

\section{Proposed Method}\label{sec:proposedmethod}
\begin{figure}[t]
\centering
\begin{tikzpicture}[x=0.0098cm, y=-0.0068cm, font=\sffamily\tiny,
    var/.style={circle, draw, minimum size=0.42cm, inner sep=0pt, font=\scriptsize},
    fac/.style={rectangle, fill=black, minimum size=0.12cm, inner sep=0pt},
    lbl/.style={align=center, font=\sffamily\tiny, inner sep=0.3pt},
    link/.style={densely dashed},
    own/.style={dashed, semithick},
    task/.style={dotted, semithick}]

  \definecolor{boxR}{RGB}{250,217,213}\definecolor{boxB}{RGB}{204,229,255}
  \draw[rounded corners=0.25cm, fill=boxR, draw={rgb,255:red,174;green,65;blue,50}]
       (-440,400) rectangle (-120,818);
  \draw[rounded corners=0.25cm, fill=boxB, draw={rgb,255:red,54;green,57;blue,61}]
       (120,400) rectangle (440,818);

  \definecolor{aFill}{RGB}{176,227,230}\definecolor{aLine}{RGB}{14,128,136}
  \definecolor{cFill}{RGB}{255,242,204}\definecolor{cLine}{RGB}{214,182,86}
  \node[var, fill=aFill, draw=aLine] (a1) at (-210,520) {$a^1_t$};
  \node[var, fill=aFill, draw=aLine] (a2) at ( 210,520) {$a^2_t$};
  \node[var, fill=cFill, draw=cLine] (c1) at (-210,642) {$c^1_t$};
  \node[var, fill=cFill, draw=cLine] (c2) at ( 210,642) {$c^2_t$};
  \node[var, fill=gray, draw=gray]   (r1) at (-210,736) {$r^1_t$};
  \node[var, fill=gray, draw=gray]   (r2) at ( 210,736) {$r^2_t$};
  \node[var, fill=white]             (v)  at (   0,462) {$v^{12}_t$};

  \node[fac] (fc1)  at (-335,642) {};   %
  \node[fac] (fc2)  at ( 335,642) {};   %
  \node[fac] (fr1)  at (-335,736) {};   %
  \node[fac] (fr2)  at ( 335,736) {};   %
  \node[fac] (fa1)  at (-210,581) {};   %
  \node[fac] (fa2)  at ( 210,581) {};   %
  \node[fac] (fv)   at (   0,520) {};   %
  \node[fac] (fcol) at (   0,642) {};   %

  \node[inner sep=0pt] (robot1) at (-405,445) {\includegraphics[width=0.45cm]{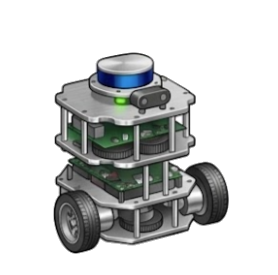}};
  \node[inner sep=0pt] (robot2) at ( 405,445) {\includegraphics[width=0.45cm]{Images/robot.png}};
  \node[inner sep=0pt] (t1) at ( -84,462) {\includegraphics[width=0.38cm]{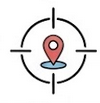}};
  \node[inner sep=0pt] (t2) at (  84,462) {\includegraphics[width=0.38cm]{Images/task.png}};

  \draw[own]  (fc1) -- (c1);   \draw[own] (fc2) -- (c2);
  \draw[own]  (fr1) -- (r1);   \draw[own] (fr2) -- (r2);
  \draw[link] (a1) -- (fa1) -- (c1);
  \draw[link] (a2) -- (fa2) -- (c2);
  \draw[link] (a1) -- (fv) -- (a2);
  \draw[link] (fv) -- (v);
  \foreach \n in {c1,c2,r1,r2} \draw[link] (fcol) -- (\n);
  \draw[task] (fc1) -- (t1);  \draw[task] (fc1) -- (t2);
  \draw[task] (fc2) -- (t1);  \draw[task] (fc2) -- (t2);

  \node[lbl, right=1pt of robot1, font=\sffamily\tiny\bfseries] {Robot 1};
  \node[lbl, left=1pt of robot2, font=\sffamily\tiny\bfseries] {Robot 2};
  \node[lbl, above=1pt of t1] {\tiny Task 1};
  \node[lbl, above=1pt of t2] {\tiny Task 2};
  \node[lbl, above=0pt of v, font=\sffamily\tiny] {Convergence\\State};
  \node[lbl, anchor=north, fill=white] at (   0,531) {Convergence\\Factor};
  \node[lbl, anchor=east, fill=boxR] at (-219,581) {Assignment Factor};
  \node[lbl, anchor=north, fill=boxR] at (-335,655) {Task Evaluation\\Factor};
  \node[lbl, anchor=north] at (-335,749) {Regret Evaluation\\Factor};
  \node[lbl, anchor=north, fill=white] at (   0,657) {Task\\Collision\\Avoidance\\Factor};
  \node[lbl, anchor=west] at (238,527) {Assignment\\Preference\\State};
  \node[lbl, below=0pt of c2, fill=boxB] {Task State};
  \node[lbl, below=1pt of r2] {Regret State};
\end{tikzpicture}
\caption{Overview of the distributed GBPTA factor graph, where variable nodes (circles) and factors (squares) enforce one-to-one assignment.}
    \label{overview}
\end{figure}

In this section, the task allocation problem is formulated as a factor graph and solved using \gls{gbp}. As illustrated in Fig.~\ref{overview}, the formulation introduces five factors that model (1) task evaluation, (2) regret evaluation, (3) task collision avoidance, (4) assignment, and (5) convergence. The following subsections describe each factor in detail.

\subsection{Task Evaluation Factor}
The task evaluation factor, denoted by $f^{c_i}_t(\mathbf{c}^{i}_t)$, assesses the state of the tasks, $\mathbf{c}^{i}_t$, for robot $i$ at time $t$. 
It represents the robot's belief of the cost associated with each potential task assignment. 
The observation model for this factor is: %
\begin{equation}
h^c(\mathbf{c}^i_t)= {\mathbf{c}^i_t}. 
\end{equation}
For this factor, measurement $\mathbf{z}^{c_i}_t$ represents the observed state of tasks for robot $i$. The likelihood of the state given the observation is then modeled by the Gaussian distribution in Eq.~\eqref{gaussian}, where the residual $\mathbf{z}^{c_i}_t - h^c(\mathbf{c}^i_t)$ is weighted by the information matrix $\Omega_{s}$ to account for observation uncertainty.
\begin{myhighlightbox}
    {Example: Observed vs. Predicted Task Costs ($i=1$)}
    
    Continuing with Robot 1 and $N_q=3$ tasks, we compare the internal state $\mathbf{c}^1_t$ with an observation $\mathbf{z}^{c_1}_t$ affected by sensor noise.
    
    \begin{minipage}[t]{0.45\textwidth}
        {Internal State $h^c(\mathbf{c}^1_t)$:}
        $$\mathbf{c}^{1}_{t} = \begin{bmatrix} 5.2 \\ 12.0 \\ 3.5 \end{bmatrix}$$
        (The robot's current belief)
    \end{minipage}
    \hfill
    \begin{minipage}[t]{0.5\textwidth}
        {Observation $\mathbf{z}^{c_1}_t$:}
        $$\mathbf{z}^{c_1}_t = \begin{bmatrix} 5.3 \\ 11.8 \\ 3.6 \end{bmatrix}$$
        (Noisy sensor measurement)
    \end{minipage}
    
    {Residual ($\mathbf{z}^{c_1}_t - h^c(\mathbf{c}^1_t)$):}
    $$\text{Residual} = \begin{bmatrix} 5.3 - 5.2 \\ 11.8 - 12.0 \\ 3.6 - 3.5 \end{bmatrix} = \begin{bmatrix} 0.1 \\ -0.2 \\ 0.1 \end{bmatrix}$$
    
    The information matrix $\Omega_{s}$ will weight this residual to determine how much the robot should trust this new observation versus its prior belief.
\end{myhighlightbox}
\noindent

\subsection{\texorpdfstring{Regret Evaluation Factor}{Regret Factor}}
The regret factor, $f^{r_i}_t(\mathbf{r}^{i}_t)$, measures the relative disadvantage, i.e., the opportunity cost, of assigning specific tasks to a robot. It evaluates the benefit of a particular task by considering alternative selections and quantifying the corresponding regret. The observation model for this factor is defined as follows:
\begin{equation}
h^r(\mathbf{r}^i_t) = \mathbf{r}^i_t,
\end{equation}
where $\mathbf{r}^{i}_t$ is the regret vector for robot $i$ at time $t$. 
Each element of the vector represents the associated regret of performing a specific task. 
The measurement $\mathbf{z}^{r_i}_t$ defines the regret.
Each element $z^{r_{ij}}_t$ of the vector $\mathbf{z}^{r_i}_t$ represents the regret associated with robot $i$ selecting task $j$, computed as:
\begin{equation}
z^{r_{ij}}_t = - \sum_{k \neq j} c^{ik}_t,
\label{eq:regret_calc}
\end{equation}
where $c^{ik}_t$ represents the cost of alternative tasks. The beleif and residual is subsequently computed using Eq.~\eqref{gaussian}.

\begin{myhighlightbox}
    {Example: Calculating Regret $\mathbf{z}^{r_1}_t$ for Robot 1 ($N_q=3$)}
    
    Recall Robot 1's costs: $c^{11}_t = 5.2$, $c^{12}_t = 12.0$, $c^{13}_t = 3.5$. The regret for each task is the negative sum of the \textit{other} available task costs:
    
    \begin{itemize}
        \item {Regret for Task 1 ($j=1$):} \\
        $z^{r_{11}}_t = -(c^{12}_t + c^{13}_t) = -(12.0 + 3.5) = -15.5$
        \item {Regret for Task 2 ($j=2$):} \\
        $z^{r_{12}}_t = -(c^{11}_t + c^{13}_t) = -(5.2 + 3.5) = -8.7$
        \item {Regret for Task 3 ($j=3$):} \\
        $z^{r_{13}}_t = -(c^{11}_t + c^{12}_t) = -(5.2 + 12.0) = -17.2$
    \end{itemize}
    
    The resulting measurement vector is:
    $$\mathbf{z}^{r_1}_t = \begin{bmatrix} -15.5 \\ -8.7 \\ -17.2 \end{bmatrix}$$
    
    Selecting Task 3 (the lowest cost task) results in the highest absolute regret ($-17.2$), reflecting the significant loss of opportunity if the other, more expensive tasks were chosen instead.
\end{myhighlightbox}
\noindent

\subsection{\texorpdfstring{Task Collision Avoidance Factor}{Task Collision Avoidance Factor}}

To prevent multiple robots from selecting the same task, a task collision avoidance factor is introduced. This pairwise factor, denoted by$\smash{f^{ct_{ij}}_t(\mathbf{c}^{i}_{t}, \mathbf{c}^{j}_{t},\mathbf{r}^{i}_{t},\mathbf{r}^{j}_{t})}$, considers the task states and associated regrets for both robot $i$ and robot $j$. Let $\mathbf{u}^{\ell}_t = \mathbf{c}^{\ell}_t + \mathbf{r}^{\ell}_t$ denote the combined utility vector, i.e., the sum of the state and regret of tasks, for robot $\ell \in \{i, j\}$, representing the total weighted cost of each task at time $t$. 

The task collision avoidance factor works by penalizing configurations where two robots, $i$ and $j$, have a high probability of being assigned to the same task. By applying the softmin function~\cite{bishop2006pattern} to the combined utility $\mathbf{u}^{\ell}_t$, the factor generates a probability distribution over all possible tasks. If both robots express a high preference for the same task $k$, the factor increases the local cost, pushing one of the robots toward its second-best alternative.

Softmin allows the model to maintain differentiability and enables
probabilistic task assignment, which is needed for gradient-based optimization and robust decision-making under uncertainty. 
Given a vector $\mathbf{x} = [x_1, x_2, \dots, x_n]^{\top}$, the softmin function $\operatorname{SM}(\mathbf{x}): \mathbb{R}^n \to \mathbb{R}^n$ is defined as~\cite{bishop2006pattern}:
\begin{equation}
\operatorname{SM}(\mathbf{x})_i = \frac{e^{-x_i}}{\sum_{j=1}^n e^{-x_j}}.
\end{equation}
The softmin function transforms the utility vector $\mathbf{u}^\ell_t$ into a probability distribution $\boldsymbol{\pi}^\ell_t$, where each element $\pi^{\ell k}_t$ represents the probability of robot $\ell$ selecting task $k$.

The softmin function assigns higher probability to tasks with lower combined state and regret, resulting in task selection probabilities $\boldsymbol{\pi}^i_t$ and $\boldsymbol{\pi}^j_t$ for robots $i$ and $j$, respectively. 
\begin{equation}
\boldsymbol{\pi}^\ell_t = \operatorname{SM}(\mathbf{u}^\ell_t), \quad \ell \in \{i, j\}.
\end{equation}
To check how likely two robots will select the same task, the cosine similarity of their utility distributions is calculated:
\begin{align}
\kappa^{ij}_t = (\boldsymbol{\pi}^i_{t})^\top \boldsymbol{\pi}^j_t. \label{eq:match_score}
\end{align}
The match score $\kappa^{ij}_t$ acts as a scalar activation level for the collision factor; it remains near zero if the robots prefer different tasks and approaches one if their preferences conflict.

To softly allocate penalty between the two robots, we define element-wise softmin weights as:
\begin{equation}
\mathbf{w}^l_t
= \kappa^{ij}_t \cdot
\frac{e^{\beta \mathbf{u}^l_t}}{e^{\beta \mathbf{u}^i_t} + e^{\beta \mathbf{u}^j_t}},
\quad \ell \in \{i, j\},
\label{eq:w_combined}
\end{equation}
where $\beta$ controls the smoothness of the approximation. As $\beta \to \infty$, the function approximates a hard decision. 
Finally, the task collision avoidance factor is implemented via the observation function $h^{ct_{ij}}_t(\cdot)$, which relates the current task costs and regrets to a penalty-based correction:
\begin{equation}
h^{ct_{ij}}_t(\mathbf{c}^i_t, \mathbf{c}^j_t, \mathbf{r}^i_t, \mathbf{r}^j_t) = p \cdot \begin{bmatrix} \mathbf{w}^i_t \\ \mathbf{w}^j_t \end{bmatrix} - \begin{bmatrix} \mathbf{c}^i_t \\ \mathbf{c}^j_t \end{bmatrix},
\label{eq:vector_form}
\end{equation}
where $p$ is a scaling constant that determines the strength of the collision penalty.

The measurement vector $\mathbf{z}^{ct_{ij}}_t$ is defined as a zero vector, representing a target state with zero assignment conflict. By minimizing the difference between this zero-target and the observation function in \eqref{eq:vector_form}, the framework forces the robots to negotiate and diverge from shared task preferences.

\begin{myhighlightbox}
    {Example: Utility $\mathbf{u}^\ell_t$, Softmin $\boldsymbol{\pi}^\ell_t$, and Match Score $\kappa^{12}_t$}
    
    Using previous values for $i=1$ and $j=2$ with $N_q=3$ tasks. Suppose the combined utility (Cost + Regret) results in:
    
        {Robot 1 ($i=1$):}
        $$\mathbf{u}^1_t = \begin{bmatrix} -10.3 \\ -3.5 \\ -13.7 \end{bmatrix} \xrightarrow{\text{SM}} \boldsymbol{\pi}^1_t \approx \begin{bmatrix} 0.03 \\ 0.00 \\ \mathbf{0.97} \end{bmatrix}$$
        (Strongly prefers Task 3)
        {Robot 2 ($j=2$):}
        $$\mathbf{u}^2_t = \begin{bmatrix} -1.2 \\ -12.4 \\ -3.5 \end{bmatrix} \xrightarrow{\text{SM}} \boldsymbol{\pi}^2_t \approx \begin{bmatrix} 0.00 \\ \mathbf{0.99} \\ 0.01 \end{bmatrix}$$
        (Strongly prefers Task 2)
    
    \vspace{0.4cm}
    {1. Match Score (Conflict Check):}
    $$\kappa^{12}_t = (\boldsymbol{\pi}^1_t)^\top \boldsymbol{\pi}^2_t$$
    $$\kappa^{12}_t  \approx (0.03)(0.0) + (0.0)(0.99) + (0.97)(0.01) = {0.0097}$$
    
    The resulting score is near 0. Both robots prefer different tasks (T3 vs T2), so the collision penalty is negligible.
    
    \vspace{0.3cm}
    {2. Conflict Scenario:} If $\boldsymbol{\pi}^2_t$ also had 0.97 for Task 3, then $\kappa^{12}_t \approx 0.94$. The factor would then apply the penalty weight $\mathbf{w}^\ell_t$ to push one robot toward its second-best choice.
\end{myhighlightbox}
\noindent 

\vspace{2pt}
\subsection{\texorpdfstring{Assignment Factor}{Assignment Factor}}
The assignment factor, $f^{a_i}_t(\mathbf{c}^{i}_t, \mathbf{a}^{i}_t)$, is responsible for selecting the task with the minimum state, where the state is the cost vector $\mathbf{c}^i_t$ (as defined in Eq. \eqref{eq:state_task}). Since the discrete selection process is non-differentiable, we utilize a softmin-based observation model to provide a smooth approximation:
\begin{equation}
h^a(\mathbf{c}^{i}_t, \mathbf{a}^{i}_t) = \boldsymbol{\psi}(\mathbf{c}^i_t) - \mathbf{a}^i_t,
\label{eq:assignment_factor}
\end{equation}
where $\mathbf{a}^i_t$ is the assignment belief vector for robot $i$. 
Initially, the assignment belief vector $\mathbf{a}^i_0$ is set to a uniform distribution, where $a^{ik}_0 = 1/N_q, \forall k \in \{1, \dots, N_q\}$, indicating an undecided state where all tasks are equally likely to be assigned. 
The term $\boldsymbol{\psi}(\mathbf{c}^i_t)$ is the softmin transformation defined as:
\begin{equation}
\psi^k = \frac{e^{-\beta c^{ik}_t}}{\sum_{j=1}^{N_q} e^{-\beta c^{ij}_t}},
\label{eq:softmin}
\end{equation}
where $\psi^k$ denotes the $k$-th component of the vector $\boldsymbol{\psi}$, representing the probability that task $k$ is the optimal choice for robot $i$.  
The measurement vector $\mathbf{z}^a_t$ is defined as a zero vector. This ensures that the residual is minimized when the robot's assignment belief $\mathbf{a}^i_t$ aligns perfectly with the differentiable task selection $\boldsymbol{\psi}(\mathbf{c}^i_t)$.

To extract a discrete assignment from this probabilistic framework, a threshold $\tau$ is applied to the assignment belief. If the preference for a specific task $j$ exceeds this threshold (i.e., $a^{ij}_t > \tau$), the task is considered selected, and we set $s^{ij}_t = 1$.

\begin{myhighlightbox}
    {Example: Evolution from Initial $\mathbf{a}_0^1$ to Assignment $\mathbf{s}_t^1$}
    
    Using Robot 1's costs: $\mathbf{c}^1_t = [5.2, 12.0, 3.5]^\top$ and $\beta=1.0$.
    \vspace{0.2cm}
    
    {1. Initial State (Undecided):}
    At $t=0$, the belief is uniform across $N_q=3$ tasks:
    $$\mathbf{a}^1_0 = \begin{bmatrix} 1/3 \\ 1/3 \\ 1/3 \end{bmatrix} \approx \begin{bmatrix} 0.33 \\ 0.33 \\ 0.33 \end{bmatrix}$$
    
    {2. Softmin Target $\boldsymbol{\psi}(\mathbf{c}^1_t)$:}
    The factor calculates the probability of each task being optimal based on low cost:
    $$\boldsymbol{\psi}(\mathbf{c}^1_t) \approx \begin{bmatrix} 0.15 \\ 0.00 \\ 0.85 \end{bmatrix} \quad \text{(Task 3 has highest probability)}$$
    
    {3. Convergence and Selection ($\tau=0.5$):}
    As the optimization minimizes the residual $h^a$, the belief $\mathbf{a}^1_t$ moves toward $\boldsymbol{\psi}$. Once $a^{13}_t > 0.5$:
    $$\mathbf{s}^1_t = \begin{bmatrix} 0 \\ 0 \\ 1 \end{bmatrix}$$
\end{myhighlightbox}
\noindent

\subsection{Convergence Factor}
The convergence factor, $f^{v_{ij}}_t(\mathbf{a}^i_t,\mathbf{a}^j_t)$, monitors whether the global assignment constraints defined in Eq.~\eqref{eq:optimization} are satisfied across the entire swarm. It provides a differentiable measure of the total overlap between the assignment belief vectors of all robot pairs. The measurement function for this factor is:%
\begin{equation}
h^{v_{ij}}(\mathbf{a}^i_t,\mathbf{a}^j_t) = - v^{ij}_t + (\mathbf{a}^i_t)^\top \mathbf{a}^j_t,
\end{equation}
where $v^{ij}_t$ is a scalar variable representing the conflict between robots $i$ and $j$ and each of them keeps a copy of that.
The $(\mathbf{a}^i_t)^\top \mathbf{a}^j_t$ represents the actual conflict. In a collision-free assignment, it should be less than a threshold, indicating orthogonality. Optimization pushes $v^{ij}_t$ to accurately reflect the sum of the overlap between robot $i$ and robot $j$. The observation for this factor, $\mathbf{z}^{v_{ij}}_t$, is set to zero to drive the swarm toward a state of mutual orthogonality. The optimization pushes the assignment vectors $\mathbf{a}$ to become orthogonal (zero overlap) so they can satisfy the $\mathbf{z}^{v_{ij}}_t$ goal.    

If the convergence measure satisfies $v^{ij}_t$ $\le \epsilon$ for a predefined tolerance $\epsilon > 0$, the task assignment preference vectors are considered approximately orthogonal between robots $i$ and $j$. If all convergence status variables are less than or equal to $\epsilon$ ($v_t^{ij}\leq \epsilon, \quad \forall i,j \in N_p$), the method is considered to have converged. This state implies minimal pairwise overlap, ensuring that robots have reached a consensus on distinct task selections and that the constraints in Eq.~\eqref{eq:optimization} are satisfied.

\begin{myhighlightbox}
    {Example: Global Conflict $v_t$ and Orthogonality Check}
    
    Consider our two robots with their belief vectors $\mathbf{a}^1_t$ and $\mathbf{a}^2_t$.
    \vspace{0.2cm}

    {1. High Conflict State (Both prefer Task 3):}
    $$\mathbf{a}^1_t = \begin{bmatrix} 0.1 \\ 0.1 \\ \mathbf{0.8} \end{bmatrix}, \quad \mathbf{a}^2_t = \begin{bmatrix} 0.0 \\ 0.2 \\ {0.8} \end{bmatrix}$$
    Actual Conflict $= (\mathbf{a}^1_t)^\top \mathbf{a}^2_t = (0.1)(0) + (0.1)(0.2) + (0.8)(0.8) = {0.66}$\\
    \textit{Status:} $v^{12}_t \approx 0.66 > \varepsilon$. Constraints are violated; robots are fighting for Task 3.

    \vspace{0.3cm}
    {2. Converged State (Orthogonal/Distinct):}
    $$\mathbf{a}^1_t = \begin{bmatrix} 0.1 \\ 0.1 \\ \mathbf{0.8} \end{bmatrix}, \quad \mathbf{a}^2_t = \begin{bmatrix} 0.1 \\ \mathbf{0.8} \\ 0.1 \end{bmatrix}$$
    Actual Conflict $= (0.1)(0.1) + (0.1)(0.8) + (0.8)(0.1) = \mathbf{0.17}$
    \textit{Status:} As $v^{12}_t \to 0$, the vectors become orthogonal. Once $v^{12}_t \le \varepsilon$, the swarm has reached a consensus on distinct tasks.
\end{myhighlightbox}
\noindent 

\subsection{Distributed GBP Solver}
\label{subsec:gbp_solver}
Given the factor graph formulation described above, the optimal task assignment is obtained by minimizing the total energy of the system via \gls{gbp}. 
Unlike centralized approaches, this framework allows each robot to locally compute its assignment belief $\mathbf{a}^i_t$ and iteratively negotiate with neighbors to resolve conflicts.
The distributed solver proceeds as follows:

\noindent {\bf Step 1:} 
At time step $t$, each robot $i$ observes the environment to compute the cost vector $\mathbf{c}^i_t$ and regret vector $\mathbf{r}^i_t$. 
The assignment belief vector is initialized to a uniform distribution, $\mathbf{a}^i_t \leftarrow [1/N_q, \dots, 1/N_q]^\top$, representing maximum uncertainty. %

\noindent {\bf Step 2:} 
The solver executes an iterative loop where robots exchange information and update %
beliefs. In each iteration $k$:
\begin{enumerate}[leftmargin=*]
    \item \textbf{Factor Linearization:} Each robot linearizes the measurement functions of its connected factors,e.g., the collision avoidance factor $h^{ct_{ij}}$ \eqref{eq:vector_form} and assignment factor $h^a$ \eqref{eq:assignment_factor}, linearized around the current belief $\mathbf{a}^i_t$.
    
    \item \textbf{Message Computation:} Robots compute outgoing messages to their neighbors. For the collision avoidance factor, robot $i$ sends its current projected preference $\boldsymbol{\pi}^i_t$ %
    to robot $j$. This allows robot $j$ to evaluate the match score $\kappa^{ij}_t$ \eqref{eq:match_score} and determine the collision penalty.
    
    \item \textbf{Belief Update:} Robots aggregate incoming messages from all factors (unary: cost, regret; pairwise: collision avoidance). The belief $\mathbf{a}^i_t$ is updated by minimizing the linearized squared error between the measurement functions and the zero-target observations ($\mathbf{z} = \mathbf{0}$). This pulls the belief toward a state that balances low individual cost with low inter-robot conflict.
\end{enumerate}

\noindent {\bf Step 3:} 
At the end of each iteration, the global convergence factor $h^v$ is evaluated %
via a consensus check. 
The algorithm terminates when the conflict measure satisfies $v_t \leq \varepsilon$.
Upon convergence, the discrete task assignment is extracted by applying the selection threshold $\tau$.

\color{black}
\section{Applied Problems: \gls{pe} and \gls{MRPD} Scenarios}\label{sec:appliedproblems}
In this section, we utilize the factor graph detailed in Sec.~\ref{sec:proposedmethod} to solve the task allocation problem in two well-known problems: \gls{pe} and \gls{MRPD}. In both problems, robots aim to navigate to the task while avoiding collisions with each other and obstacles. 
{At each iteration, robots update their state estimates, perform task allocation based on the current estimates, and subsequently generate motion plans toward the assigned tasks.}

\subsection{Pursuit-Evasion}
In this scenario, we consider a team of $N_p$ pursuers and a team of $N_q$ evaders operating in $\mathbb{R}^2$.   If pursuers outnumber evaders $(N_p > N_q)$, some pursuers will remain unassigned.
 The pursuers aim to intercept the evaders to prevent them from reaching a predefined goal. An evader $j$ is considered captured if the Euclidean distance between any pursuer $i$ and the evader is less than a capture threshold $d_c$:
\begin{equation}
\exists i \in \{1, .. N_p\}, \exists j \in \{1, .. N_q\} : \| \mathbf{x}^{p_i}_t - \mathbf{x}^{q_j}_t \| \leq d_c,
\label{eq:capturing_condition}
\end{equation}
where $\mathbf{x}^{p_i}_t$ and $\mathbf{x}^{q_j}_t$ denote the poses of the $i^{\text{th}}$ pursuer and $j^{\text{th}}$ evader at time $t$, respectively, see {Sec}.~\ref{sec:proposedmethod}. %

The \gls{pe} problem is solved by integrating the factor graph shown in Fig.~\ref{fig:pe} to estimate evader poses and plan collision-free pursuer trajectories. 
A dedicated task allocation factor graph ensures a one-to-one assignment between pursuers and evaders. Beyond the coordination variables, we incorporate kinematic factors representing the motion of both pursuers and evaders, denoted by $f^{d{p_i}}_{t}$ and $f^{d{q_i}}_{t}$, respectively. Specifically, $f^{d{p_i}}_{t}$ characterizes the motion model of the $i^{\text{th}}$ pursuer between time $t-1$ and $t$, while $f^{d{q_i}}_{t}$ characterizes the $i^{\text{th}}$ evader's motion over the same interval, as detailed in Sec.~\ref{sec:factors}.

\subsection{Package Pickup and Delivery}
In the \gls{MRPD} scenario, a set of $N_p$ robots is tasked with transporting $N_q$ packages from pickup locations to designated destinations. Each robot $i$ is characterized by a carrying capacity $L^i$, while each package $j$ has a specific weight $W^j$. A feasible assignment is strictly defined by the capacity constraint $L^i \geq W^j$. 

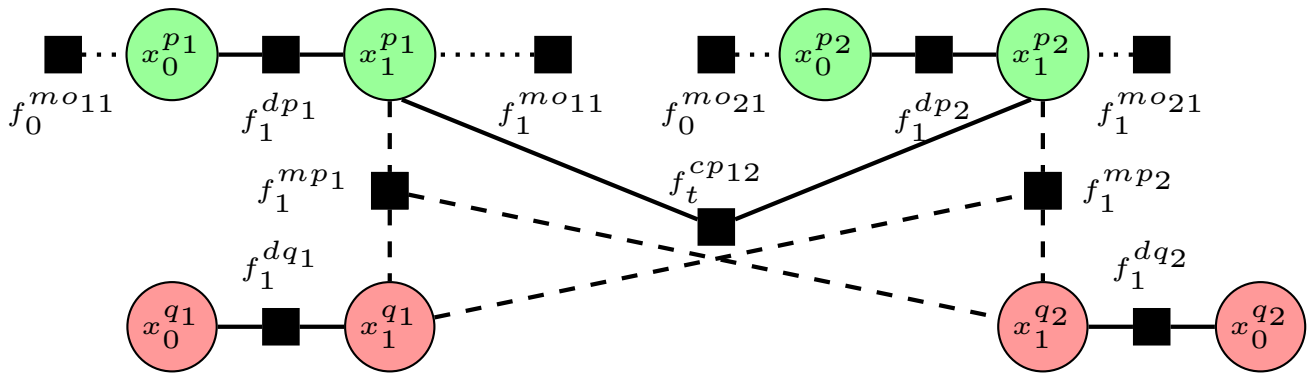
\begin{figure}[t]
\centering
\begin{tikzpicture}[x=0.72cm, y=0.6cm]
    \foreach \pos/\name/\color in {{(0,0)/x_{1}^{q_1}/red!40}, {(-2,0)/x_{0}^{q_1}/red!40},{(8,0)/x_{0}^{q_2}/red!40},{(6,0)/x_{1}^{q_2}/red!40},{(0,3)/x_{1}^{p_{1}}/green!40},{(-2,3)/x_{0}^{p_{1}}/green!40},{(4,3)/x_{0}^{p_{2}}/green!40},{(6,3)/x_{1}^{p_{2}}/green!40}}
        \node[circle,draw,fill=\color,minimum size=.25cm,inner sep=1pt,font=\tiny] (\name) at \pos {$\name$};
    \foreach \pos/\name in {{(0,1.5)/f3},{(6,1.5)/f10},{(3,1.1)/f13}}
        \node[rectangle,draw,fill=black,minimum size=0.1cm] (\name) at \pos {};
    \foreach \pos/\name/\label/\text in {{(5,3)/f17/$f^{dp_2}_1$},{(-1,3)/f12/$f^{dp_1}_1$}}
        \node[rectangle,draw,fill=black,minimum size=0.1cm,label={[font=\tiny]270:\text}] (\name) at \pos {};
    \foreach \pos/\name/\label/\text in {{(-1,0)/1/$f_1^{dq_1}$},{(7,0)/5/$f_1^{dq_2}$}}
        \node[rectangle,draw,fill=black,minimum size=0.1cm,label={[font=\tiny]90:\text}] (\name) at \pos {};
    \foreach \pos/\name/\label/\text in {{(1.5,3)/fo1/$f_1^{mo_{11}}$},{(-3,3)/fo2/$f_{0}^{mo_{11}}$}}
        \node[rectangle,draw,fill=black,minimum size=0.1cm,label={[font=\tiny]270:\text}] (\name) at \pos {};
    \foreach \pos/\name/\label/\text in {{(7,3)/fo8/$f_{1}^{mo_{21}}$},{(3,3)/fo7/$f_{0}^{mo_{21}}$}}
        \node[rectangle,draw,fill=black,minimum size=0.1cm,label={[font=\tiny]270:\text}] (\name) at \pos {};
    \foreach \pos/\name/\label/\text in {{(0,1.5)/$f_{1}^{mp_{1}}$}}
        \node[rectangle,draw,fill=black,minimum size=0.1cm,label={[font=\tiny]180:\text}] (\name) at \pos {};
    \foreach \pos/\name/\label/\text in {{(6,1.5)/$f_{1}^{mp_{2}}$}}
        \node[rectangle,draw,fill=black,minimum size=0.1cm,label={[font=\tiny]0:\text}] (\name) at \pos {};
    \foreach \source/\target/\color in {x_{1}^{p_{1}}/f12/black,f12/x_{0}^{p_{1}}/black}
        \path (\source) edge[draw=\color, thick] (\target);
    \foreach \source/\target/\color in {x_{0}^{p_{2}}/f17/black,f17/x_{1}^{p_{2}}/black,x_{0}^{q_2}/5/black,x_{1}^{q_2}/5/black,x_{0}^{q_1}/1/black,x_{1}^{q_1}/1/black}
        \path (\source) edge[draw=\color, thick] (\target);
    \foreach \source/\target/\color in {x_{1}^{p_{1}}/f3/black,f3/x_{1}^{q_1}/black,f3/x_{1}^{q_2}/black,x_{1}^{p_{2}}/f10/black,x_{1}^{q_1}/f10/black,f10/x_{1}^{q_2}/black}
        \path (\source) edge[draw=\color,dashed, thick] (\target);
    \foreach \source/\target/\color in {{fo1/x_{1}^{p_{1}}/black},{fo2/x_{0}^{p_{1}}/black},{fo7/x_{0}^{p_{2}}/black},{fo8/x_{1}^{p_{2}}/black}}
        \path (\source) edge[draw=\color,dotted, thick] (\target);
    \draw[thick] (f13) -- (x_{1}^{p_{1}}.-75);
    \draw[thick] (f13) -- (x_{1}^{p_{2}}.-105);
    \node[font=\tiny, above=-2.5pt of f13] {$f^{cp_{12}}_t$};
\end{tikzpicture}
\caption{The factor graph representation for the PE problem or any problem that involves moving tasks. Green nodes represent the variables associated with the poses of the pursuers. Red nodes are poses of evaders. Squares represent the constraints between the variables, including motion models (e.g. $f_1^{dp_1}$), measurements of the robots (e.g. $f_1^{mp_1}$) or landmarks (e.g. $f_{1}^{mo_{11}}$), and robot collision avoidance factor (e.g. $f^{cp_{12}}_t$).}
\label{fig:pe}
\end{figure}

Estimation and planning are performed using the factor graph framework shown in Fig.~\ref{fig:pe}. Since the packages are static targets, the factor graph excludes kinematic task factors, distinguishing this from the \gls{pe} problem. To enforce the feasibility of assignments, the task evaluation factor incorporates a capacity-aware regularization term. This term accounts for both the Euclidean distance to the task and the hard constraint $L^{i} \geq W^{j}$, ensuring that robots are only assigned to packages within their physical capabilities.

\subsection{Factor Formulations}\label{sec:factors}
To implement GBPTA for the \gls{pe} and \gls{MRPD} scenarios, seven additional factor types are used. These are organized into four groups: kinematic, measurement, avoidance, and planning, mostly inherited from Robot Web~\cite{murai2023robot} and GBPPlanner~\cite{patwardhan2022distributing}.

\subsubsection{Kinematic Factors}
The kinematic factors model the relative displacement between consecutive poses of the robots and dynamic tasks~\cite{dellaert2017factor}. The robot kinematic factor is denoted by $f^{dp}_t(\mathbf{x}^{p_i}_t, \mathbf{x}^{p_i}_{t-1})$, while the factor for moving tasks is represented by $f^{dq}_t(\mathbf{x}^{q_j}_t, \mathbf{x}^{q_j}_{t-1})$. 

These factors are implemented as Gaussian likelihoods where the cost is derived from the motion residual. The observation functions for the task and robot kinematics are:
\begin{align}
    h_{t}^{dq_j}(\mathbf{x}_{t}^{q_j}, \mathbf{x}_{t-1}^{q_j}) &= \|\mathbf{x}_{t}^{q_{j}} \boxminus \mathbf{x}_{t-1}^{q_{j}}\|_{{\Omega}_t^q}^2, \label{eq:dynamic_factor_evader} \\
    h_{t}^{dp_{i}}(\mathbf{x}_{t}^{p_i}, \mathbf{x}_{t-1}^{p_i}) &= \|\mathbf{x}_{t}^{p_{i}} \boxminus \mathbf{x}_{t-1}^{p_{i}}\|_{{\Omega}_t^p}^2, \label{eq:dynamic_factor_pursuer}
\end{align}
where $\|\cdot\|_{{\Omega}}$ is the Mahalanobis distance weighted by the information matrix ${\Omega}$. %
The $\boxminus$ operator computes the pose difference %
on the $SE(2)$ manifold~\cite{smith1990estimating}.

\subsubsection{Measurement Factors} 
Measurement factors model the relative constraints between robots, tasks, and fixed landmarks~\cite{dellaert2017factor}. The measurement factor between robot $i$ and task $j$ is denoted by $f^{mp_{ij}}_t$, while the factor between robot $i$ and landmark $j$ is represented by $f^{mo_{ij}}_t$. The associated observation functions are defined as:
\begin{align}
    h_t^{mp_{ij}}(\mathbf{x}^{q_{j}}_{t}, \mathbf{x}^{p_i}_{t}) &= \|\mathbf{z}^{q_{j}}_{t} \boxminus g(\mathbf{x}^{q_{j}}_{t}, \mathbf{x}^{p_{i}}_{t})\|_{{\Omega}_t^{pq}}^2, \label{eq:measurement_Factor} \\
    h_t^{mo_{ij}}(\mathbf{x}^o_j, \mathbf{x}^{p_i}_{t}) &= \|\mathbf{z}^{o_j}_{t} \boxminus g(\mathbf{x}^o_j, \mathbf{x}^{p_{i}}_{t})\|_{{\Omega}_t^{po}}^2, \label{eq:measurement_Factor_obs}
\end{align}
where $g(\cdot)$ denotes the sensor observation model, $\mathbf{z}$ represents the received measurement, and $\mathbf{x}$ denotes the estimated poses. The cost $h_t^{mp_{ij}}$ penalizes the discrepancy between the expected relative pose of the $j^{\text{th}}$ task and its actual observation by the $i^{\text{th}}$ robot, while $h_t^{mo_{ij}}$ enforces consistency with static landmarks $\mathbf{x}^o_j$ to bound global estimation error.

\subsubsection{Planning Factor} 
The planning factor, denoted by $f^{movp_{j}}_t(\mathbf{x}^{q_j}_t, \mathbf{x}^{p_i}_t)$, generates a path for the robots toward their assigned task locations. Each robot $i$ attempts to minimize the distance to the estimated pose of task $j$, denoted by $\mathbf{x}^{q_j}_t$. The cost associated with this planning factor is \cite{patwardhan2022distributing}:
\begin{align}
    h_{t}^{movp_{j}}(\mathbf{x}^{q_j}_{t}, \mathbf{x}_{t}^{p_i}) &= \|\mathbf{x}^{q_j}_{t} \boxminus \mathbf{x}_{t}^{p_i}\|_{{\Omega}_t^{pq}}^2, \label{eq:plan_factor}
\end{align}
where the residual is the relative pose difference on the manifold. %

\subsubsection{Avoidance Factors}
The avoidance factors are designed to prevent collisions with other robots and environmental obstacles. To maintain a safety margin of radius $d_s$ between robots, the robot collision avoidance factor $f^{cp_{ij}}_t(\mathbf{x}^{p_i}_t, \mathbf{x}^{p_j}_t)$ is defined. The associated cost function, $h_t^{cp_{ij}}$ is \cite{patwardhan2022distributing}:

\begin{align}
    h_t^{cp_{ij}}(\mathbf{x}^{p_i}_t, \mathbf{x}^{p_j}_t) = 
    \begin{cases}
        \left\| 1 - \frac{d_{p}}{c_{1}} \right\|_{{\Omega}_t^p}^2 & \text{if } d_p < d_s \\
        0 & \text{if } d_p \geq d_s
    \end{cases},
    \label{eq:collision_Factor}
\end{align}
where $d_p = \|\mathbf{x}^{p_i}_t \boxminus \mathbf{x}^{p_j}_t\|$ represents the inter-robot distance. 

Similarly, an obstacle avoidance factor $f^{op_{ik}}_t(\mathbf{x}^{p_i}_t, \mathbf{x}^{o_k})$ is defined to maintain a safety bubble of radius $d_{so}$ around obstacles. The corresponding cost function, $h_t^{op_{ik}}$, is given by:

\begin{align}
    h_t^{op_{ik}}(\mathbf{x}^{p_i}_t) = 
    \begin{cases}
        \left\| 1 - \frac{d_{o}}{c_{2}} \right\|_{{\Omega}_t^o}^2 & \text{if } d_o < d_{so} \\
        0 & \text{if } d_o \geq d_{so}
    \end{cases},
    \label{eq:obs_factor}
\end{align}
where $d_o$ is the distance between the $i^{\text{th}}$ robot and the $k^{\text{th}}$ obstacle, and $c_1, c_2$ are scaling constants used to tune the penalty gradient.

\section{Experiments}\label{sec:results}
This section evaluates GBPTA via simulation and real-world trials, comparing it against baselines across various conditions. Simulations were developed in Python using Pygame~\cite{pygame}.  Hardware tests utilized an Intel i7-11700K CPU (8 cores, 16 threads). An interactive demo for \gls{pe} and \gls{MRPD} scenarios is available at: \href{https://gbpta.github.io/demo}{https://gbpta.github.io/demo}. All simulation experiments are conducted over 100 simulated runs.

\begin{figure}[t]
\centering

\begin{minipage}[c]{0.38\linewidth}
\centering
\begin{tikzpicture}[scale=0.75]
\begin{axis}[
    xlabel={\footnotesize X Position},
    ylabel={\footnotesize Y Position},
    tick label style={font=\footnotesize},
    label style={font=\footnotesize},
    axis equal image,
    grid=major,
    width=5cm,
    height=5cm,
    xmin=550, xmax=1450,
    ymin=150, ymax=1000,
]

\foreach \i in {0,...,29} {
    \addplot[color=green!70!black, thick, mark=none]
        table [x=GT_x, y=GT_y, col sep=comma] {trajectories/p\i.csv};
    \addplot[only marks, mark=*, mark size=1.8pt, color=green!70!black, fill=green!70!black]
        table [x expr=\thisrow{GT_x}, y expr=\thisrow{GT_y}, col sep=comma,
               restrict expr to domain={\coordindex}{0:0}] {trajectories/p\i.csv};
    \addplot[color=black, thick, dashed, mark=none]
        table [x=Est_x, y=Est_y, col sep=comma] {trajectories/p\i.csv};
}

\foreach \i in {0,...,29} {
    \addplot[color=red!70!black, thick, mark=none]
        table [x=GT_x, y=GT_y, col sep=comma] {trajectories/e\i.csv};
    \addplot[only marks, mark=*, mark size=1.8pt, color=red!70!black, fill=red!70!black]
        table [x expr=\thisrow{GT_x}, y expr=\thisrow{GT_y}, col sep=comma,
               restrict expr to domain={\coordindex}{0:0}] {trajectories/e\i.csv};
    \addplot[color=black, thick, dashed, mark=none]
        table [x=Est_x, y=Est_y, col sep=comma] {trajectories/e\i.csv};
}
\end{axis}
\end{tikzpicture}
\end{minipage}%
\hfill
\begin{minipage}[c]{0.38\linewidth}
\centering
\begin{tikzpicture}[scale=0.75]
\begin{axis}[
    xlabel={\footnotesize X Position},
    tick label style={font=\footnotesize},
    label style={font=\footnotesize},
    axis equal image,
    grid=major,
    width=5cm,
    height=5cm,
    xmin=550, xmax=1450,
    ymin=150, ymax=1000,    
]

\foreach \i in {0,...,29} {
    \addplot[color=green!70!black, thick, mark=none]
        table [x=GT_x, y=GT_y, col sep=comma] {A/p\i.csv};
    \addplot[only marks, mark=*, mark size=1.8pt, color=green!70!black, fill=green!70!black]
        table [x expr=\thisrow{GT_x}, y expr=\thisrow{GT_y}, col sep=comma,
               restrict expr to domain={\coordindex}{0:0}] {A/p\i.csv};
    \addplot[color=black, thick, dashed, mark=none]
        table [x=Est_x, y=Est_y, col sep=comma] {A/p\i.csv};
}
\foreach \i in {0,...,29} {
    \addplot[color=red!70!black, thick, mark=none]
        table [x=GT_x, y=GT_y, col sep=comma] {A/e\i.csv};
    \addplot[only marks, mark=*, mark size=1.8pt, color=red!70!black, fill=red!70!black]
        table [x expr=\thisrow{GT_x}, y expr=\thisrow{GT_y}, col sep=comma,
               restrict expr to domain={\coordindex}{0:0}] {A/e\i.csv};
    \addplot[color=black, thick, dashed, mark=none]
        table [x=Est_x, y=Est_y, col sep=comma] {A/e\i.csv};
}
\end{axis}
\end{tikzpicture}
\end{minipage}%
\hfill
\begin{minipage}[c]{0.22\linewidth}
\centering
\begin{tikzpicture}
\node[font=\tiny, inner sep=0pt] {
\begin{tabular}{l}
    \tikz[baseline=-0.5ex]\draw[red!70!black, thick] (0,0) -- (0.35,0); \hspace{0.5mm} Evader Traj. \\[2.5mm]
    \tikz[baseline=-0.5ex]\draw[green!70!black, thick] (0,0) -- (0.35,0); \hspace{0.5mm} Pursuer Traj. \\[2.5mm]
    \tikz[baseline=-0.5ex]\draw[black, thick, dashed] (0,0) -- (0.35,0); \hspace{0.5mm} Predicted Traj. \\[2.5mm]
    \tikz[baseline=-0.5ex]\fill[red!70!black] (0.175,0) circle (1.8pt); \hspace{0.5mm} Evader Start \\[2.5mm]
    \tikz[baseline=-0.5ex]\fill[green!70!black] (0.175,0) circle (1.8pt); \hspace{0.5mm} Pursuer Start
\end{tabular}
};
\end{tikzpicture}
\end{minipage}

\caption{Comparison of trajectories in two \gls{pe} scenarios. In both experiments, there are 30 robots and 30 tasks.}
\label{fig:combined_trajectories}
\end{figure}
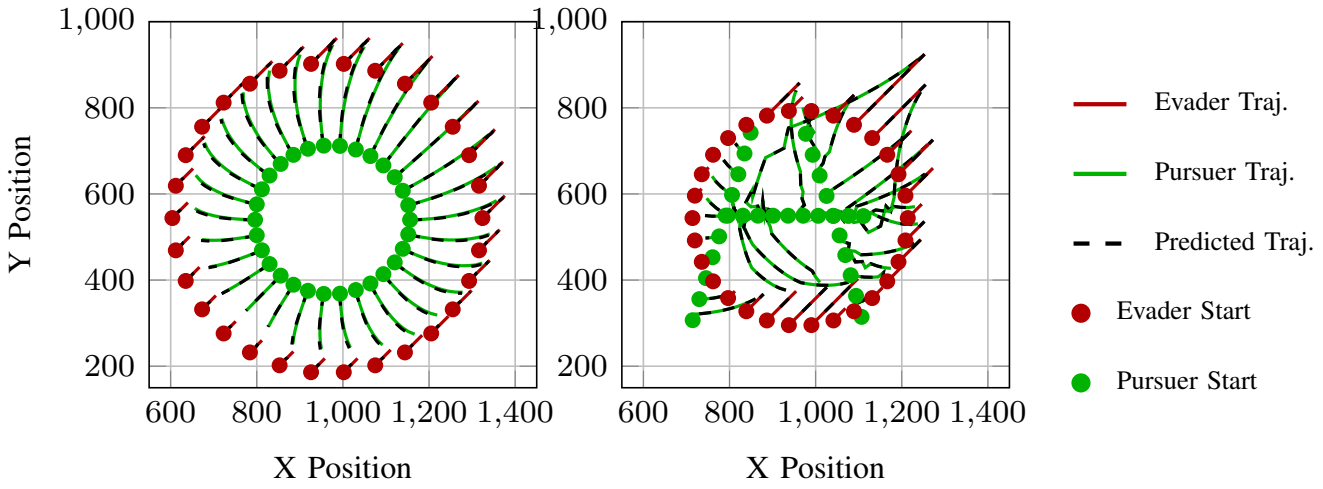

GBPTA was evaluated across diverse scenarios, including \gls{pe} with dynamic trajectories (Fig.~\ref{fig:combined_trajectories}). In a \gls{pe} case with 30 pursuers (green circles) and 30 evaders (red circles), robots traveled an average of 182~m.

\subsection{Comparison with State-of-the-Art Methods}
GBPTA was benchmarked against distributed and centralized methods over 100 simulations with four robots and four tasks in a $1920 \times 1080$~pixel environment. Performance was measured via the average total robot--task distance:
\begin{equation}
    D_{\text{avg}} = \frac{1}{N} \sum_{k=1}^{N} \sum_{i=1}^{N_p} \|\mathbf{x}^{p_i} - \mathbf{x}^{qa_i}\|, \label{eq:avg_dist}
\end{equation}
where $N$ is $100$ runs, and $\mathbf{x}^{qa_i}$ is the task assigned to robot~$i$. For fairness, it is assumed that the poses of the robots and the positions of the tasks are known. %
DANCeRS does not provide a one-to-one assignment and is therefore excluded from the comparison in this experiment. As shown in Table~\ref{table:benchmark}, GBPTA achieves the lowest distance among non-centralized approaches (blue highlights), that is 23.95\% improvement over distributed Hungarian and 3.18\% over CBBA. 
{It is important to highlight that while CBBA requires every agent to maintain a complete copy of the Winning Bids List for all tasks in the system, making it a decentralized method. This global data requirement can be seen as a limitation in truly large-scale distributed environments. In contrast, GBPTA is a fully distributed method that achieves coordination through local message passing, avoiding the need for each agent to store the global assignment state.}
GBPTA also remains within 3\% of the centralized Hungarian~\cite{kuhn1955hungarian} and PDAGA~\cite{lu2024parallel} methods (green highlights). While the Hungarian algorithm is faster, it is centralized and assumes perfect information. 
\begin{table}[t]
\centering
\caption{%
Mean and standard deviation of total distance and compute time across approaches. Blue marks the best distributed result; green marks the overall best, including centralized.}
\scriptsize
\setlength{\tabcolsep}{4pt} %
\begin{tabular}{@{}ll>{\centering\arraybackslash}p{2.7cm}@{\hspace{2pt}}>{\centering\arraybackslash}p{2cm}@{}}
\toprule
Type & Method &
Avg Distance (m)$\downarrow$ &
Computation Time (ms)$\downarrow$ \\
\midrule

\multirow{3}{*}{Distributed}
& GBPTA (ours)
& \cellcolor{blue!20}\textcolor{blue!70!black}{\textbf{1458 $\pm$ 423}}
& \cellcolor{blue!20}\textcolor{blue!70!black}{\textbf{2.33 $\pm$ 1.04}} \\

& Dist. Hungarian~\cite{chopra2017distributed}
& 1917 $\pm$ 568
& 2.42 $\pm$ 0.05 \\

& ADMM~\cite{parikh2011admm}
& 2119 $\pm$ 532
& 2.34 $\pm$ 0.15 \\

& CBBA~\cite{choi2009consensus}
& 1506 $\pm$ 442
& 5.95 $\pm$ 1.22 \\

\midrule
\multirow{5}{*}{Centralized}
& PDAGA~\cite{lu2024parallel}
& 1420 $\pm$ 420
& 61.5 $\pm$ 0.87 \\

& Hungarian~\cite{kuhn1955hungarian}
& \cellcolor{green!20}\textcolor{green!70!black}{\textbf{1419 $\pm$ 420}}
& \cellcolor{green!20}\textcolor{green!70!black}{\textbf{0.9 $\pm$ 7.7}} \\

& MRMTA~\cite{osooli2023multi}
& 2265 $\pm$ 482
& 0.2 $\pm$ 0.02 \\

& Market-based~\cite{otte2017multi}
& 1531 $\pm$ 448
& 31 $\pm$ 4.6 \\

& Hybrid SUS~\cite{chen2023hybrid}
& 1467 $\pm$ 498
& 836 $\pm$ 123 \\

\bottomrule
\end{tabular}
\label{table:benchmark}
\end{table}

Task execution efficiency was evaluated utilizing makespan~\cite{pinedo1992scheduling}. Makespan is the total time required to complete a set of tasks, measured from the start of the first task to the completion of the last task.
Over 100 simulation runs with different numbers of robots and packages, we compare GBPTA with the centralized Hungarian algorithm, a distributed version of Sequential Greedy task allocation~\cite{suresh2024greedy}, and DANCeRS~\cite{patwardhan2026dancers}. Robots and packages are randomly placed in a $150 m \times 150 m$ scene. As shown in Fig.~\ref{fig:dancers_comparison}, GBPTA outperforms Sequential Greedy and DANCeRS. On average, it reduces the makespan, shown by solid bars, by 8.9\% and 19.3\% compared with Sequential Greedy for 4 and 8 robots, respectively. It also reduces the makespan by about 52\% and 63.5\% compared with DANCeRS for 4 and 8 robots, respectively. GBPTA also reduces the total distance traveled by the robots compared with DANCeRS and Sequential Greedy, as shown by the dashed bars. GBPTA achieves comparable results against Hungarian that is a centralized method.

To evaluate the performance of GBPTA in large-scale scenarios, we compare it with CBBA and DANCeRS. %
Robots are allowed to communicate only with neighboring robots within their communication range. The communication radius is set to 100 m ($c_r = 100$). For a fair comparison, all methods use GBPTA's robot pose and task position estimates for task allocation. For this experiment pursuers and evaders are randomly placed in a $150 m \times 150 m$ scene. As shown in Fig.~\ref{fig:total_distance_scalability}, GBPTA consistently achieves the lowest total travel distance across all team sizes, reducing it by 0.9\%, and 8.06\% relative to CBBA, and DANCeRS, respectively, with 64 robots and tasks. The total travel distance increases with team size for all methods. %

\subsection{Attribute Scalability and Energy Efficiency}
GBPTA scales effectively as additional task attributes, such as robot capacity, energy levels, and package weights, are integrated into the factor graph. We evaluated this by comparing distance-only allocation against a multi-feature model (remaining energy, weight of packages, capacity of robots). As shown in Fig.~\ref{fig:energy_comparison}, incorporating these constraints significantly reduces total energy consumption. %
As shown in Fig.~\ref{fig:energy_comparison}, over 100 trials, the energy usage decreases when robot energy, package weight, and robot capacity are considered in task allocation, with reductions of 6.4\% and 20\% observed for 4 and 8 robots, respectively, in 100 simulated experiments.

\begin{figure}[t]
\centering

\begin{tikzpicture}

\begin{axis}[
    ybar,
    width=8.2cm,
    height=4.2cm,
    bar width=5pt,
    xlabel={\scriptsize Number of Robots$/$Number of Tasks},
    xlabel shift=-5pt,
    ylabel={\scriptsize Makespan (s)$\downarrow$},
    symbolic x coords={8,16},
    xtick=data,
    xticklabels={$4/4$, $8/8$}, %
    ymin=0,
    ymax=140,
    enlarge x limits={abs=1.8cm},
    ymajorgrids=true,
    grid style={dashed,gray!30},
    tick label style={font=\footnotesize},
    label style={font=\footnotesize},
    scaled y ticks=false,
    yticklabel style={
        /pgf/number format/fixed,
        /pgf/number format/precision=0,
        font=\footnotesize
    },
    error bars/y dir=both,
    error bars/y explicit,
    legend image code/.code={
        \draw[#1,fill] (0cm,-0.08cm) rectangle (0.3cm,0.1cm);
    },
    legend style={
        at={(.55,1)},
        anchor=north east,
        draw=black,
        fill=white,
        font=\tiny,
        legend columns=2,
        /tikz/every even column/.append style={
            column sep=0.1cm
        },
        row sep=0.1pt,
    },
]
\addplot+[
    bar shift=-24pt,
    fill=blue!40,
    draw=blue!70!black,
    error bars/.cd,
    y dir=both,
    y explicit
]
coordinates {
    (8,33.5) +- (0,5.6)
    (16,32.8) +- (0,7.8)
};

\addplot+[
    bar shift=-16pt,
    fill=red!20,
    draw=red!70!black,
    error bars/.cd,
    y dir=both,
    y explicit
]
coordinates {
    (8,33.79) +- (0,6.18)
    (16,35.17) +- (0,7.28)
};

\addplot+[
    bar shift=-8pt,
    fill=green!20,
    draw=green!50!black,
    error bars/.cd,
    y dir=both,
    y explicit
]
coordinates {
    (8,36.73) +- (0,7.39)
    (16,44.3) +- (0,7.52)
};
\addplot+[
    bar shift=0pt,
    fill=orange!20,
    draw=orange!80!black,
    error bars/.cd,
    y dir=both,
    y explicit
]
coordinates {
    (8,69.37) +- (0,24.5)
    (16,96.9) +- (0,34.4)
};
\legend{
    Hungarian (Cent.),
    GBPTA (ours),
    Seq. Greedy,
    \
    DANCeRS
}
    \end{axis}
\begin{axis}[
    ybar,
    width=8.2cm,
    height=4.2cm,
    bar width=5pt,
    axis y line*=right,
    axis x line=none,
    symbolic x coords={8,16},
    xtick=\empty,
    ymin=0,
    ymax=140,
    enlarge x limits={abs=1.8cm},
    ylabel={\scriptsize Total Distance ($\times 10$m)$\downarrow$},
    tick label style={font=\footnotesize},
    label style={font=\footnotesize},
    scaled y ticks=false,
    yticklabel style={
        /pgf/number format/fixed,
        /pgf/number format/precision=0,
        font=\footnotesize
    },
    axis background/.style={
        fill=none
    },
    legend style={draw=none},
]

\addplot+[
    bar shift=8pt,
    fill=blue!40,
    draw=blue!70!black,
    dashed,
    postaction={
        pattern=north east lines,
        pattern color=blue!70!black
    },
    error bars/.cd,
    y dir=both,
    y explicit
]
coordinates {
    (8,17.970) +- (0,3.128)
    (16,29.945) +- (0,5.718)
};

\addplot+[
    bar shift=16pt,
    fill=red!20,
    draw=red!70!black,
    dashed,
    postaction={
        pattern=north east lines,
        pattern color=red!70!black
    },
    error bars/.cd,
    y dir=both,
    y explicit
]
coordinates {
    (8,18.240) +- (0,3.253)
    (16,33.438) +- (0,6.978)
};

\addplot+[
    bar shift=24pt,
    fill=green!20,
    draw=green!50!black,
    dashed,
    postaction={
        pattern=north east lines,
        pattern color=green!50!black
    },
    error bars/.cd,
    y dir=both,
    y explicit
]
coordinates {
    (8,18.715) +- (0,3.502)
    (16,40.927) +- (0,4.206)
};
\addplot+[
    bar shift=32pt,
    fill=orange!20,
    draw=orange!80!black,
    dashed,
    postaction={
        pattern=north east lines,
        pattern color=orange!80!black
    },
    error bars/.cd,
    y dir=both,
    y explicit
]
coordinates {
    (8,26.674) +- (0,7.9800)
    (16,51.102) +- (0,13.872)
};

\end{axis}

\end{tikzpicture}
\caption{Comparison of makespan (solid bars) and total distance (dashed bars) for different numbers of robots and tasks in the 
\gls{MRPD} scenario.
GBPTA achieves lower makespan and total distance compared to distributed baselines.
Robots and packages are randomly placed in a $150 m \times 150 m$ scene. }
\label{fig:dancers_comparison}
\vspace{2mm}
\centering
    \begin{tikzpicture}
\begin{axis}[
    ybar,
    legend image code/.code={
        \draw[#1,fill] (0cm,-0.08cm) rectangle (0.3cm,0.1cm);
    },
    bar width=7pt,
    width=8.5cm,
    height=4.2cm,
    xlabel={\scriptsize Number of Robots$/$Number of Tasks},
    xlabel shift=-5pt,
    ylabel={\scriptsize Total Distance ($\times 10^1$m)$\downarrow$},
    symbolic x coords={8,16,32,64},
    xtick=data,
    xticklabels={$4/4$, $8/8$, $16/16$, $32/32$}, 
    ymin=0,
    ymax=90,
    enlarge x limits={abs=1.4cm},
    ymajorgrids=true,
    grid style={dashed,gray!30},
    legend style={
        at={(0.25   ,1)},
        anchor=north east,
        draw=black,
        fill=white,
        font=\tiny,
        legend columns=1,
        /tikz/every even column/.append style={column sep=0.4cm},
        row sep=0.5pt,
    },
    tick label style={font=\footnotesize},
    label style={font=\footnotesize},
    error bars/y dir=both,
    error bars/y explicit,
    scaled y ticks=false,
    yticklabel style={
        /pgf/number format/fixed,
        /pgf/number format/precision=0,
        font=\footnotesize
    },
]

\addplot+[
    fill=blue!40,
    error bars/.cd,
    y dir=both,
    y explicit
]
coordinates {
    (8,12.1)     +- (0,4.8)
    (16,18.3) +- (0,5.4)
    (32,34.8) +- (0,6.9)
    (64,64) +- (0,15.2)
};

\addplot+[
    fill=red!20,
    error bars/.cd,
    y dir=both,
    y explicit
]
coordinates {
    (8,12.51)    +- (0,4.5)
    (16,21.10)    +- (0,5.6)
    (32,36.2)  +- (0,9.54)
    (64,64.6) +- (0,15.6)
};

\addplot+[
    fill=yellow!20,
    error bars/.cd,
    y dir=both,
    y explicit
]
coordinates {
    (8,13.38)     +- (0,5.19)
    (16,22.5)   +- (0,7.82)
    (32,37.9)   +- (0,8.07)
    (64,69.16)   +- (0,15.9)
};

\legend{GBPTA (ours), CBBA, DANCeRS, CBBA Noisy Comm.}

\end{axis}
\end{tikzpicture}
\caption{Comparison of the total distance traveled by all robots for different numbers of pursuers and evaders using GBPTA, CBBA and DANCeRS. %
Pursuers and evaders are randomly placed in a $150 m \times 150 m$ scene. Overall, GBPTA achieves the lowest total travel distance across all team sizes.}
\label{fig:total_distance_scalability}
\vspace{2mm}
\centering
\scalebox{1}{  %
\begin{tikzpicture}
\begin{axis}[
    ybar,
    legend image code/.code={\draw[#1,fill] (0cm,-0.08cm) rectangle (0.3cm,0.1cm);},
    bar width=15pt,
    width=5cm,
    height=3cm,
    xlabel={\scriptsize Number of Robots},
    xlabel shift=-5pt,
    ylabel={\scriptsize Utilized Energy},
    tick label style={font=\footnotesize},
    label style={font=\footnotesize},
    symbolic x coords={4,8},
    xtick=data,
    ymin=0,
    enlarge x limits=0.5,
    grid=major,
    grid style={dashed,gray!30},
    legend style={
        at={(1.05,0.5)},    %
        anchor=west,        %
        draw=black,
        fill=white,
        font=\scriptsize,
        legend columns=1,    %
        row sep=3pt          %
    },
    legend image post style={
        /tikz/mark size=0pt,
        /tikz/bar width=15pt,
        /tikz/solid
    },
    error bars/y dir=both,
    error bars/y explicit
]

\addplot[ybar,fill=blue!50,draw=black,
    error bars/.cd, y explicit
]
coordinates {
    (4,804) +- (0,481)
    (8,1300) +- (0,670)
};
\addlegendentry{Not Considering Energy}

\addplot[ybar,fill=red!60,draw=black,
    error bars/.cd, y explicit
]
coordinates {
    (4,753) +- (0,383)
    (8,1046) +- (0,419)
};
\addlegendentry{Considering Energy}

\end{axis}
\end{tikzpicture}
}
\caption{\footnotesize Utilized energy across team sizes in \gls{MRPD} (package weights and robot capacities: 25--50\,kg), showing lower energy consumption when remaining battery energy is included as an allocation criterion.}\label{fig:energy_comparison}
\end{figure}

\subsection{Performance Under Realistic Communication Degradation}

In this section, the impact of packet loss, asynchronous message passing, and message delays on GBPTA performance is presented. For packet loss, makespan is evaluated for four robots and four packages under varying message loss rates. Results are averaged over 100 simulation runs, with each run consisting of 20 iterations per timestep. As shown in Fig.~\ref{fig:makespan_drop_fraction}, GBPTA remains robust even when up to 30\% of messages are dropped, exhibiting only a modest increase in makespan.

Over 100 simulation runs, the effects of asynchronous message passing and delayed messages with four pursuers and four evaders are shown in Fig.~\ref{fig:utility_time_limit}. The ``No Delay'' case represents the scenario in which message passing is synchronized, while asynchronous message passing is represented by the dashed bar. %
The total distance between robots and their assigned tasks increases by 7\% under asynchronous message passing. The total distance between robots and their assigned tasks increases by 1.6\%, 3.8\%, and 6.5\% when one robot sends its messages after 5, 10, and 15 seconds, respectively.

\begin{figure}[t]
\centering

\begin{tikzpicture}
\begin{axis}[
    boxplot/draw direction=y,
    width=8cm,
    height=4cm,
    xlabel={\scriptsize Fraction of Dropped Messages},
    ylabel={\scriptsize Makespan (s)$\downarrow$},
    xlabel shift=-5pt,
    ymin=0,
    ymax=1000,
    xmin=-0.05,
    xmax=1.05,
    xtick={0,0.1,0.2,0.3,0.4,0.5,0.6,0.7,0.8,0.9},
    xticklabel style={font=\footnotesize},
    tick label style={font=\footnotesize},
    label style={font=\footnotesize},
    enlarge x limits={abs=0.03},
    scaled y ticks=false,
    yticklabel style={
        /pgf/number format/fixed,
        /pgf/number format/precision=0,
        font=\footnotesize
    },
    grid=both,
    grid style={dashed,gray!30},
    boxplot={
        box extend=0.04,
        every whisker/.style={solid},
        every box/.style={solid}, %
    },
]

\addplot+[
    draw=black,
    fill=teal!40,
    fill opacity=1,
    boxplot prepared={
        draw position=0, lower whisker=0, lower quartile=32.18, median=64.36, upper quartile=106.52, upper whisker=148.68,
    },
] coordinates {};

\addplot[draw=black, fill=teal!40, fill opacity=1, boxplot prepared={draw position=0.1, lower whisker=24.83, lower quartile=50.40, median=75.97, upper quartile=101.54, upper whisker=127.11}] coordinates {};
\addplot[draw=black, fill=teal!40, fill opacity=1, boxplot prepared={draw position=0.2, lower whisker=0, lower quartile=40.16, median=80.31, upper quartile=124.67, upper whisker=169.03}] coordinates {};
\addplot[draw=black, fill=teal!40, fill opacity=1, boxplot prepared={draw position=0.3, lower whisker=1.92, lower quartile=39.95, median=77.97, upper quartile=116.00, upper whisker=154.02}] coordinates {};
\addplot[draw=black, fill=teal!40, fill opacity=1, boxplot prepared={draw position=0.4, lower whisker=0, lower quartile=58.30, median=116.59, upper quartile=190.99, upper whisker=265.39}] coordinates {};
\addplot[draw=black, fill=teal!40, fill opacity=1, boxplot prepared={draw position=0.5, lower whisker=0, lower quartile=58.85, median=117.70, upper quartile=198.39, upper whisker=279.07}] coordinates {};
\addplot[draw=black, fill=teal!40, fill opacity=1, boxplot prepared={draw position=0.6, lower whisker=0, lower quartile=59.83, median=119.65, upper quartile=224.66, upper whisker=329.66}] coordinates {};
\addplot[draw=black, fill=teal!40, fill opacity=1, boxplot prepared={draw position=0.7, lower whisker=0, lower quartile=81.18, median=162.36, upper quartile=270.62, upper whisker=378.88}] coordinates {};
\addplot[draw=black, fill=teal!40, fill opacity=1, boxplot prepared={draw position=0.8, lower whisker=0, lower quartile=132.94, median=265.87, upper quartile=429.36, upper whisker=592.85}] coordinates {};
\addplot[draw=black, fill=teal!40, fill opacity=1, boxplot prepared={draw position=0.9, lower whisker=45.42, lower quartile=258.24, median=471.06, upper quartile=683.88, upper whisker=896.70}] coordinates {};

\end{axis}
\end{tikzpicture}
\caption{Effect of the message drop fraction on the makespan. %
Box plots summarize 100 runs (four robots, four packages).
GBPTA remains robust even when up to 30\% of messages are dropped.}
\label{fig:makespan_drop_fraction}
\vspace{1.5mm}
\centering
\begin{tikzpicture}
\begin{axis}[
    ybar,
    bar width=10pt,
    width=8cm,
    height=3cm,
    xlabel={\scriptsize Time Delay (s)},
    ylabel={\scriptsize Total Distance (m)},
    xlabel shift=-5pt,    
    ymin=1100,
    ymax=2300,
    xmin=0.5,
    xmax=5.5,
    xtick={1,2,3,4,5},
    xticklabels={No Delay,5,10,15,Asynchronous},
    xticklabel style={
        rotate=0,
        font=\footnotesize
    },
    tick label style={font=\footnotesize},
    label style={font=\footnotesize},
    grid=both,
    grid style={dashed,gray!30},
    enlarge x limits={abs=0.1},
    scaled y ticks=false,
    yticklabel style={
        /pgf/number format/fixed,
        /pgf/number format/precision=0,
        font=\footnotesize
    },
]

\addplot+[
    bar shift=0pt,
    draw=black,
    fill=teal!40,
    error bars/.cd,
        y dir=both,
        y explicit
]
coordinates {
    (1,1565.08) +- (0,541.11)
    (2,1591.90) +- (0,463.67)
    (3,1625.17) +- (0,458.49)
    (4,1667.96) +- (0,445.59)
};

\addplot+[
    bar shift=0pt,
    draw=black,
    fill=teal!40,
    postaction={pattern=north east lines},
    error bars/.cd,
        y dir=both,
        y explicit
]
coordinates {
    (5,1676.33) +- (0,501.21)
};

\end{axis}
\end{tikzpicture}
\caption{Effect of message delays on the average utility when there are four pursuers and four evaders in the scene. The ``No Delay'' case represents the baseline without any delays, while the dashed bar represents asynchronous message passing. GBPTA is able to maintain a similar assignment utility when robots send messages with delays or when message passing is asynchronous, with only a slight increase in utility compared with the synchronous case.}
\label{fig:utility_time_limit}
\end{figure}
\subsection{Time Complexity, Convergence, and %
Parameters }

Despite lacking general loopy convergence guarantees, GBP is supported theoretically in sparse graphs~\cite{yates2026belief} and empirically in robotics~\cite{murai2023robot, patwardhan2022distributing}. 
In GBPTA, each robot has time complexity $\mathcal{O}(N_p K N_q)$, where $N_p$ is the number of robots, $K$ is the iteration count, and $N_q$ is the number of tasks, since evaluating the task-conflict factor takes $\mathcal{O}(N_q)$ operations. Experimentally, $K \le N_p - 1$ iterations sufficed (Fig.~\ref{fig:timecomp_v1}), when $N_p = N_q = N$, the resulting $\mathcal{O}(N^3)$ complexity matches CBBA~\cite{choi2009consensus} and the centralized Hungarian method~\cite{kuhn1955hungarian, bertsekas1981new}.

The results in Fig.~\ref{fig:convergence_obstacles_dimension} show that GBPTA assigns and completes eight tasks with eight robots, even within a confined $250\,\mathrm{m} \times 250\,\mathrm{m}$ workspace with dense obstacles.
Each configuration is evaluated over 100 simulation runs. The makespan increases from 0.20~s with 10 obstacles to 0.99~s with 50 obstacles for the $250\,\mathrm{m}\times250\,\mathrm{m}$ workspace, indicating that GBPTA remains effective as the obstacle density increases.\

To evaluate the convergence of the proposed solution in high-density environments, where multiple robots operate within a limited space and are located close to one another with close utility estimates, four robots and four packages are randomly placed in maps of different dimensions with 10 obstacles. As shown in Fig.~\ref{fig:dimension_iteration}, the sum of the convergence values exhibits similar behavior across all scene dimensions.
\begin{table}[t]
\centering
\caption{Ablation of the factors with 8 robots and 8 tasks. \cmark/\xmark~indicate if a factor is active or removed; for Convergence factor, \cmark~marks the $\epsilon$ used. The green row is the best combination.}
\label{tab:abfactor}
\footnotesize
\setlength{\tabcolsep}{2.5pt}
\begin{tabular}{ccccc|ccc}
\hline
\multicolumn{5}{c|}{\textbf{Factors}} & \multicolumn{3}{c}{\textbf{Metrics}} \\
\hline
\multirow{2}{*}{\makecell{{Task}\\{Eval.}}} &
\multirow{2}{*}{\makecell{{Regret}\\{Eval.}}} &
\multirow{2}{*}{\makecell{{Task}\\{Collision}}} &
\multicolumn{2}{c|}{{Convergence}} &
\multirow{2}{*}{\makecell{{Make-}\\{span} (s)}} &
\multirow{2}{*}{\makecell{{Total}\\{Dist.}(m)}} &
\multirow{2}{*}{\makecell{{Repeated}\\{Assignment}}} \\
\cline{4-5}
 & & & $\epsilon{=}1.0$ & $\epsilon{=}0.9$ & & & \\
\hline
\cmark & \cmark & \cmark & \cmark & - & 91.57 & 3691.27 & 38.87\% \\
\rowcolor{green!20}\cmark & \cmark & \cmark & - & \cmark & 75.34 & 3232.47 & 0 \\
\cmark & \xmark & \cmark & \cmark & - & 88.80 & 3676 & 38.125\% \\
\cmark & \xmark & \cmark & - & \cmark & 81.83 & 3327.5 & 3.75\% \\
\xmark & \cmark & \cmark & \cmark & - & 275.43 & 7746.35 & 57.35\% \\
\xmark & \cmark & \cmark & - & \cmark & 339.49 & 7564.23 & 59.62\%\\
\cmark & \cmark & \xmark & \cmark & - & 120.83 & 3854 & 68.75\%\\
\cmark & \cmark & \xmark & - & \cmark & 165.21 & 3854.11 & 69\%\\
\hline
\end{tabular}
\end{table}
\begin{figure}[t]
\centering
\scalebox{1}{
\begin{tikzpicture}
\begin{axis}[
    ybar,
    bar width=14pt,
    width=6cm,
    height=3cm,
    xlabel={\scriptsize Number of Robots ($N$)},
    ylabel={\scriptsize Iterations},
    xlabel shift=-5pt,
    tick label style={font=\footnotesize},
    label style={font=\footnotesize},
    symbolic x coords={2,4,8,16},
    xtick=data,
    ymin=0,
    enlarge x limits=0.25,
    grid=major,
    grid style={dashed,gray!30},
    error bars/y dir=both,
    error bars/y explicit,
]

\addplot[
    ybar,
    fill=blue!60,
    draw=black
] coordinates {
    (2,1.4737) +- (0,0.9048)
    (4,2.6316) +- (0,1.2115)
    (8,5.1579) +- (0,1.6419)
    (16,9.8500) +- (0,2.9429)
};

\end{axis}
\end{tikzpicture}
}
\caption{\footnotesize %
Average iterations to convergence over 100 simulation runs.}
\label{fig:timecomp_v1}
\vspace{1.5mm}
\centering
\begin{tikzpicture}
\begin{axis}[
    width=7.5cm,
    height=3.8cm,
    xmin=0,
    xmax=4,
    ymin=0,
    ymax=5,
    axis on top,
    y dir=reverse,
    xlabel={\scriptsize Spatial Dimension ($m \times m$)},
    ylabel={\scriptsize  Obstacle Count},
    xlabel shift=-5pt,    
    xtick={0.5,1.5,2.5,3.5},
    xticklabels={
        {$250 \times 250$},
        {$250 \times 500$},
        {$500 \times 500$},
        {$1000 \times 1000$}
    },
    ytick={0.5,1.5,2.5,3.5,4.5},
    yticklabels={50,40,30,20,10},
    tick label style={font=\footnotesize},
    label style={font=\footnotesize},
    colorbar,
    colormap={papergreen}{
        rgb255(0cm)=(247,252,245)
        rgb255(1cm)=(217,240,211)
        rgb255(2cm)=(166,219,160)
        rgb255(3cm)=(116,196,118)
        rgb255(4cm)=(65,171,93)
        rgb255(5cm)=(35,139,69)
    },
    point meta min=0,
    point meta max=10,
    colorbar style={
        ytick={10,8,6,4,2},
        ylabel={\scriptsize Makespan (s)},
        ylabel style={
            rotate=0,
            at={(3.0,0.5)},
            anchor=south,
            font=\footnotesize
        }
    }
]

\addplot[
    fill=green!8!white,
    draw=white,
    line width=1pt
]
coordinates {(0,0) (1,0) (1,1) (0,1)};
\node at (axis cs:0.5,0.5) {\scriptsize 0.99};

\addplot[
    fill=green!16!white,
    draw=white,
    line width=1pt
]
coordinates {(1,0) (2,0) (2,1) (1,1)};
\node at (axis cs:1.5,0.5) {\scriptsize 1.53};

\addplot[
    fill=green!64!white,
    draw=white,
    line width=1pt
]
coordinates {(2,0) (3,0) (3,1) (2,1)};
\node at (axis cs:2.5,0.5) {\scriptsize 4.37};

\addplot[
    fill=green!100!white,
    draw=white,
    line width=1pt
]
coordinates {(3,0) (4,0) (4,1) (3,1)};
\node at (axis cs:3.5,0.5) {\scriptsize 6.37};

\addplot[
    fill=green!7!white,
    draw=white,
    line width=1pt
]
coordinates {(0,1) (1,1) (1,2) (0,2)};
\node at (axis cs:0.5,1.5) {\scriptsize 0.59};

\addplot[
    fill=green!14!white,
    draw=white,
    line width=1pt
]
coordinates {(1,1) (2,1) (2,2) (1,2)};
\node at (axis cs:1.5,1.5) {\scriptsize 1.26};

\addplot[
    fill=green!54!white,
    draw=white,
    line width=1pt
]
coordinates {(2,1) (3,1) (3,2) (2,2)};
\node at (axis cs:2.5,1.5) {\scriptsize 3.55};

\addplot[
    fill=green!77!white,
    draw=white,
    line width=1pt
]
coordinates {(3,1) (4,1) (4,2) (3,2)};
\node at (axis cs:3.5,1.5) {\scriptsize 4.95};

\addplot[
    fill=green!5!white,
    draw=white,
    line width=1pt
]
coordinates {(0,2) (1,2) (1,3) (0,3)};
\node at (axis cs:0.5,2.5) {\scriptsize 0.58};

\addplot[
    fill=green!11!white,
    draw=white,
    line width=1pt
]
coordinates {(1,2) (2,2) (2,3) (1,3)};
\node at (axis cs:1.5,2.5) {\scriptsize 1.26};

\addplot[
    fill=green!43!white,
    draw=white,
    line width=1pt
]
coordinates {(2,2) (3,2) (3,3) (2,3)};
\node at (axis cs:2.5,2.5) {\scriptsize 3.53};

\addplot[
    fill=green!68!white,
    draw=white,
    line width=1pt
]
coordinates {(3,2) (4,2) (4,3) (3,3)};
\node at (axis cs:3.5,2.5) {\scriptsize 4.33};

\addplot[
    fill=green!4!white,
    draw=white,
    line width=1pt
]
coordinates {(0,3) (1,3) (1,4) (0,4)};
\node at (axis cs:0.5,3.5) {\scriptsize 0.32};

\addplot[
    fill=green!9!white,
    draw=white,
    line width=1pt
]
coordinates {(1,3) (2,3) (2,4) (1,4)};
\node at (axis cs:1.5,3.5) {\scriptsize 0.57};

\addplot[
    fill=green!21!white,
    draw=white,
    line width=1pt
]
coordinates {(2,3) (3,3) (3,4) (2,4)};
\node at (axis cs:2.5,3.5) {\scriptsize 1.46};

\addplot[
    fill=green!54!white,
    draw=white,
    line width=1pt
]
coordinates {(3,3) (4,3) (4,4) (3,4)};
\node at (axis cs:3.5,3.5) {\scriptsize 3.43};

\addplot[
    fill=green!3!white,
    draw=white,
    line width=1pt
]
coordinates {(0,4) (1,4) (1,5) (0,5)};
\node at (axis cs:0.5,4.5) {\scriptsize 0.2};

\addplot[
    fill=green!7!white,
    draw=white,
    line width=1pt
]
coordinates {(1,4) (2,4) (2,5) (1,5)};
\node at (axis cs:1.5,4.5) {\scriptsize 0.44};

\addplot[
    fill=green!20!white,
    draw=white,
    line width=1pt
]
coordinates {(2,4) (3,4) (3,5) (2,5)};
\node at (axis cs:2.5,4.5) {\scriptsize 1.06};

\addplot[
    fill=green!39!white,
    draw=white,
    line width=1pt
]
coordinates {(3,4) (4,4) (4,5) (3,5)};
\node at (axis cs:3.5,4.5) {\scriptsize 2.42};

\end{axis}
\end{tikzpicture}
\caption{Makespan comparison under different numbers of obstacles and scene dimensions, which may result in dense, loopy factor graphs. There are eight robots and eight packages in the scene. Dimensions are given in meters. Overall, the results show that GBPTA maintains consistent makespan performance as the number of obstacles and the scene dimension increase, although the makespan also increases.}
\label{fig:convergence_obstacles_dimension}
\vspace{1.5mm}
\centering
\begin{tikzpicture}
\begin{axis}[
    xlabel={\scriptsize Iteration},
    ylabel={\scriptsize Convergence},
    xlabel shift=-5pt,
    grid=both,
    width=8cm,
    height=3cm,
    xmin=2,
    xmax=32,
    ymin=0,
    ymax=20,
    tick label style={font=\footnotesize},
    label style={font=\footnotesize},
    every axis plot/.append style={
        mark=none,
        dashed,
        line width=1.1pt
    },
    legend style={
        font=\tiny,
        at={(0.5,-0.53)},
        anchor=north,
        legend columns=3,
        /tikz/every even column/.append style={
            column sep=0.01cm
        }
    }
]
\addplot[
    blue
] coordinates {
    (0,9.0999994640764)
    (1,9.0999994640764)
    (2,9.0999994640764)
    (3,7.89999904771607)
    (4,6.79999959724632)
    (5,6.19999959724551)
    (6,6.1999995972455)
    (7,5.0999995972455)
    (8,4.49999973041535)
    (9,3.5999997304161)
    (10,3.4999997304161)
    (11,3.2999997336601)
    (12,2.79999973366017)
    (13,2.49999887430048)
    (14,2.29999887430046)
    (15,1.79999887430043)
    (16,1.69999887430043)
    (17,1.59999887430048)
    (18,1.39999887430048)
    (19,1.09999887430048)
    (20,0.599999866830086)
    (21,0.599999866830085)
    (22,0.599999866830086)
    (23,0.599999866830086)
    (24,0.599999866830085)
    (25,0.5)
    (26,0.5)
    (27,0.4)
    (28,0.3)
    (29,0.2)
    (30,0.2)
    (31,0.2)
};
\addlegendentry{{$1000\,\mathrm{m}\times1000\,\mathrm{m}$}}
\addplot[
    red
] coordinates {
    (1,9.89999999942493)
    (2,9.89999999942493)
    (3,8.29999999999999)
    (4,6.39999999999999)
    (5,5.89999999999925)
    (6,5.89999999993096)
    (7,4.6999999999317)
    (8,3.9999999999317)
    (9,3.29999999995751)
    (10,3.29999999995751)
    (11,3.09999998841615)
    (12,2.59999998841614)
    (13,2.3)
    (14,2.2)
    (15,1.9)
    (16,1.9)
    (17,1.59999956375849)
    (18,1.49999956375849)
    (19,1.29999904092416)
    (20,0.899999998880083)
    (21,0.799999998880083)
    (22,0.799999998880085)
    (23,0.799999544436252)
    (24,0.699999544436251)
    (25,0.599999544436251)
    (26,0.599999544436251)
    (27,0.599999544436251)
    (28,0.499999999999979)
    (29,0.2)
    (30,0.2)
    (31,0.2)
};
\addlegendentry{{$500\,\mathrm{m}\times500\,\mathrm{m}$}}
\addplot[
    red
] coordinates {
    (0,10.4999997962585)
    (1,10.4999997962585)
    (2,10.4999997962585)
    (3,9.19999983793165)
    (4,6.3999998848305)
    (5,5.19999993887323)
    (6,5.19999999291574)
    (7,4.19999999529037)
    (8,3.9)
    (9,2.99999999998624)
    (10,2.89999999998323)
    (11,2.29999999998757)
    (12,2.09999999980892)
    (13,2.19999999980854)
    (14,1.79999999980897)
    (15,1.49999999980897)
    (16,1.39999999717247)
    (17,1.19999999717247)
    (18,1.09999999717247)
    (19,0.899999980954028)
    (20,0.499999992848185)
    (21,0.399999999999998)
    (22,0.399999999999998)
    (23,0.399999999999998)
    (24,0.399999999999998)
    (25,0.2)
    (26,0.2)
    (27,0.2)
    (28,0.2)
    (29,0.1)
    (30,0)
    (31,0)
};
\addlegendentry{{$250\,\mathrm{m}\times250\,\mathrm{m}$}}
\addplot[
    black
] coordinates {
    (0,11.39999849104)
    (1,11.39999849104)
    (2,11.39999849104)
    (3,10.5999989182104)
    (4,8.29999936945954)
    (5,7.0999994183962)
    (6,6.49999942180042)
    (7,4.8999994960725)
    (8,4.29999949596248)
    (9,3.19999770621254)
    (10,3.09999770562183)
    (11,2.59999863862307)
    (12,2.59999863603444)
    (13,2.49999956903571)
    (14,2.29999999969048)
    (15,1.99999995681022)
    (16,1.79999995711344)
    (17,1.69999995711324)
    (18,1.39999995711762)
    (19,1.0999999570299)
    (20,0.799999957030054)
    (21,0.699999957112484)
    (22,0.699999957105126)
    (23,0.699999957105125)
    (24,0.699999957105125)
    (25,0.499999957105126)
    (26,0.299999957119739)
    (27,0.29999995711974)
    (28,0.299999957119739)
    (29,0.299999957119739)
    (30,0.199999957119739)
    (31,0.199999957119739)
};
\addlegendentry{{$125\,\mathrm{m}\times125\,\mathrm{m}$}}
\addplot[
    blue!60!black
] coordinates {
    (0,14.3999955651635)
    (1,14.3999955651635)
    (2,14.3999955651635)
    (3,11.6999966999446)
    (4,10.3999967514267)
    (5,9.19999588617693)
    (6,7.39999688545174)
    (7,5.69999832338656)
    (8,5.19999833052528)
    (9,3.89999893234583)
    (10,2.99999920727212)
    (11,2.59999920595725)
    (12,1.89999975580981)
    (13,1.79999975580969)
    (14,1.39999999868219)
    (15,1.29999999868187)
    (16,1.19999999867803)
    (17,0.899999998681613)
    (18,0.899999998681613)
    (19,0.799999998681614)
    (20,0.89999999829637)
    (21,0.599999999613928)
    (22,0.499999999980363)
    (23,0.499999999980364)
    (24,0.499999999980364)
    (25,0.499999999606539)
    (26,0.499999999347781)
    (27,0.39999999934778)
    (28,0.399999999347782)
    (29,0.399999999347781)
    (30,0.299999999344909)
    (31,0.199999999997004)
};
\addlegendentry{{$50\,\mathrm{m}\times50\,\mathrm{m}$}}
\addplot[
    red!70!black
] coordinates {
    (0,17.399998821729)
    (1,17.399998821729)
    (2,17.399998821729)
    (3,14.2999988531281)
    (4,10.7999993262313)
    (5,8.19999954204611)
    (6,6.69999963459679)
    (7,5.39999978585991)
    (8,4.099999819722)
    (9,3.79999976463436)
    (10,3.29999979655754)
    (11,3.19999794450327)
    (12,2.49999980974538)
    (13,2.39999985989981)
    (14,1.99999985995354)
    (15,1.99999985995354)
    (16,1.4999998599577)
    (17,1.09999985995887)
    (18,0.89999999449822)
    (19,0.799999996595164)
    (20,0.499999996888141)
    (21,0.399999996888141)
    (22,0.299999998756417)
    (23,0.299999998756415)
    (24,0.299999998756416)
    (25,0.099999999999995)
    (26,0.099999999999995)
    (27,0.099999999999995)
    (28,0.099999999999995)
    (29,0.099999999999995)
    (30,0.099999999999995)
    (31,0.099999999999996)
};
\addlegendentry{$25\,\mathrm{m}\times25\,\mathrm{m}$}
\end{axis}
\end{tikzpicture}
\caption{Convergence behavior of GBPTA across different scene dimensions with four randomly placed robots, four packages, and 10 obstacles. Even in limited spaces, where robots are close to each other and may have overlapping estimated utilities, GBPTA is able to converge.}
\label{fig:dimension_iteration}
\vspace{1.5mm}
\centering
\begin{tikzpicture}[
  frontier/.style={color=red!80!black},
  pset/.style={draw=red!80!black, dashed, line width=0.5pt, dash pattern=on 1.5pt off 1pt},
]
\begin{axis}[
  scale only axis,
  width=0.70\columnwidth, height=0.42\columnwidth,
  xmin=0.7, 
  xmax=1.8,
  xtick={0.75,1,1.25,1.5,1.75},
  xticklabel style={/pgf/number format/fixed, /pgf/number format/precision=2},
  minor x tick num=1,
  ymin=12, 
  ymax=22, 
  xlabel={Time to reach a conflict-free assignment (s)},
  ylabel={Optimality gap (\%)},
  label style={font=\footnotesize},
  tick label style={font=\scriptsize},
  xlabel shift=-2pt, ylabel shift=-3pt,
  grid=major, major grid style={gray!20, line width=0.3pt},
  axis line style={line width=0.4pt},
  tick style={line width=0.4pt, black},
  colormap name=viridis,
  point meta min=0, point meta max=8,
  colorbar,
  colorbar style={
    width=2mm, at={(1.025,1)},
    ytick={0,2,4,6,8},
    yticklabels={$10^{0}$,$10^{2}$,$10^{4}$,$10^{6}$,$10^{8}$},
    tick label style={font=\scriptsize},
    xlabel={$\beta$},
    xlabel style={font=\footnotesize, yshift=2pt},
    axis line style={line width=0.3pt},
    tick style={line width=0.3pt},
  },
  legend style={font=\fontsize{5}{6}\selectfont, draw=black!50, line width=0.3pt,
    fill=white, at={(0.015,0.985)}, anchor=north west, legend columns=4, column sep=10pt,
    row sep=-2.1pt, inner sep=0.8pt, nodes={inner sep=0.8pt},
    /tikz/every odd column/.append style={column sep=0pt}},
  legend image code/.code={%
    \draw[mark repeat=2, mark phase=2] plot coordinates {(0mm,0mm) (1.5mm,0mm) (3mm,0mm)};},
  legend cell align=left,
  clip mode=individual,
  grp/.style={scatter, only marks, point meta=\thisrow{lb},
    scatter/use mapped color={draw=black, fill=mapped color},
    line width=0.3pt},
]

\addplot[grp, mark=*, mark size=1.4pt] table[x=x, y=g, row sep=\\] {
  x g lb \\
  1.24729 15.17993 2.0 \\
  1.37325 15.17993 2.5 \\
  1.06766 15.17993 3.0 \\
  1.30356 15.17993 3.5 \\
  1.21309 15.63367 4.0 \\
  1.25615 17.55356 6.5 \\
  1.07158 14.27961 0.0 \\
  0.87912 16.00049 0.5 \\
  0.96215 14.10158 1.0 \\
  0.87517 13.31022 1.5 \\
  0.85243 14.62500 2.0 \\
  0.81162 15.29333 2.5 \\
  0.83140 14.70717 3.0 \\
  1.25208 16.35526 3.5 \\
  1.25307 17.33356 5.0 \\
  0.99859 16.40902 5.5 \\
  0.86548 15.46657 6.5 \\
  1.12603 16.46974 8.0 \\
};
\addlegendentry{$10^{4\text{--}5.5}$}
\addplot[grp, mark=square*, mark size=1.2pt] table[x=x, y=g, row sep=\\] {
  x g lb \\
  1.77111 16.53044 0.0 \\
  1.10040 15.14154 1.0 \\
  1.03985 14.79062 1.5 \\
  0.86886 15.74986 3.0 \\
  1.15490 16.95334 3.5 \\
  2.14529 20.68705 4.5 \\
  1.34487 20.11875 5.0 \\
  1.04433 14.92240 6.0 \\
  1.59354 19.58204 4.0 \\
  0.89157 14.84433 4.5 \\
  1.03537 16.39582 6.0 \\
  1.02341 15.94766 6.5 \\
  1.67013 19.00752 7.0 \\
  1.15758 23.65710 2.0 \\
  1.22295 20.21790 4.5 \\
  0.91510 17.71243 5.0 \\
  0.97162 16.80996 5.5 \\
  1.72771 28.10956 1.0 \\
  0.91339 24.56847 1.5 \\
  1.15648 22.00653 3.0 \\
  1.15278 15.94607 3.5 \\
  0.83574 15.82436 4.0 \\
  0.95711 15.09447 4.5 \\
  1.10235 19.33821 5.0 \\
  1.14773 14.91783 5.5 \\
  1.03328 15.88345 6.5 \\
};
\addlegendentry{$10^{6\text{--}7.5}$}
\addplot[grp, mark=triangle*, mark size=1.7pt] table[x=x, y=g, row sep=\\] {
  x g lb \\
  0.84786 19.26794 1.5 \\
  0.74762 18.13104 3.0 \\
  1.71683 19.74502 3.5 \\
  1.20862 18.15819 4.0 \\
  1.13940 17.87887 4.5 \\
  0.88717 15.49138 5.0 \\
  1.38638 16.51033 6.0 \\
  1.18514 18.84280 2.5 \\
  1.64430 15.74899 3.5 \\
  1.68848 16.13215 4.0 \\
  0.93785 17.93428 2.0 \\
  1.04843 14.69396 2.5 \\
  1.84754 19.30467 1.5 \\
  0.90796 16.18407 2.0 \\
  0.90241 16.08662 2.5 \\
  1.25421 17.98367 3.0 \\
  1.70518 21.50874 2.0 \\
};
\addlegendentry{$10^{8\text{--}10}$}
\addplot[frontier, smooth, tension=0.45, line width=0.45pt,
  legend image code/.code={%
    \draw[red!80!black, line width=0.45pt] (-0.3mm,0mm) -- (3.3mm,0mm);
    }]
  table[x=x, y=g, row sep=\\] {
  x g \\
  0.74762 18.13104 \\
  0.81162 15.29333 \\
  0.83140 14.70717 \\
  0.85243 14.62500 \\
  0.87517 13.31022 \\
};
\addlegendentry{Pareto front}
\end{axis}
\end{tikzpicture}
\caption{Time to reach a conflict-free assignment vs.\ optimality gap for each $(p,\beta)$ setting, averaged over 20 runs. Swept: $p\in\{10^{2},\dots,10^{10}\}$, $\beta\in\{10^{-2},\dots,10^{8}\}$ in half-decade steps; only settings that are conflict-free on all maps are shown. Marker shape indicates the $p$ group and marker color indicates $\beta$. 
Pareto-optimal settings are connected by red lines.}
\label{fig:time_gap}
\end{figure}
Different hyperparameters and factors affect the performance of the proposed solution. {As shown in Table~\ref{tab:abfactor}, for 8 robots and 8 tasks, removing the task evaluation factor results in a 134.01\% increase in the total distance traveled by  robots compared to the optimal configuration (highlighted in green).} Removing the task collision avoidance factor ($f^{ct_{ij}}_t$) or setting $\epsilon = 1$ in $f^{v_{ij}}_t$ results in repeated assignment rates of 69\% and 38.87\%, respectively. The assignment factor is omitted from this table because removing it violates the one-to-one constraint required for task assignment.

To study the effects of $p$ and $\beta$, we measure two metrics averaged over 20 random maps. The first is the time required to reach a conflict-free assignment. The second is the optimality gap relative to the centralized Hungarian algorithm, where solution quality is measured by the total distance between robots and their assigned tasks. We sweep $p\in\{10^{2},10^{2.5},\dots,10^{10}\}$ and $\beta\in\{10^{-2},10^{-1.5},\dots,10^{8}\}$. Of the resulting 357 parameter combinations, only 61 achieve a conflict-free assignment on all 20 maps. Fig.~\ref{fig:time_gap} shows most combinations (those within axis limits), with marker shape indicating $p$ and marker color indicating $\beta$. The Pareto front consists of five settings and reveals a trade-off between assignment time and optimality gap. The Pareto-optimal setting with $p=10^{8}$ reaches an assignment fastest but has a higher optimality gap, whereas the one with $p=10^{5.5}$ has a lower gap but takes longer. All Pareto-optimal settings have $\beta\in[10^{1.5},10^{3}]$.

\subsection{Real-World Experiments}
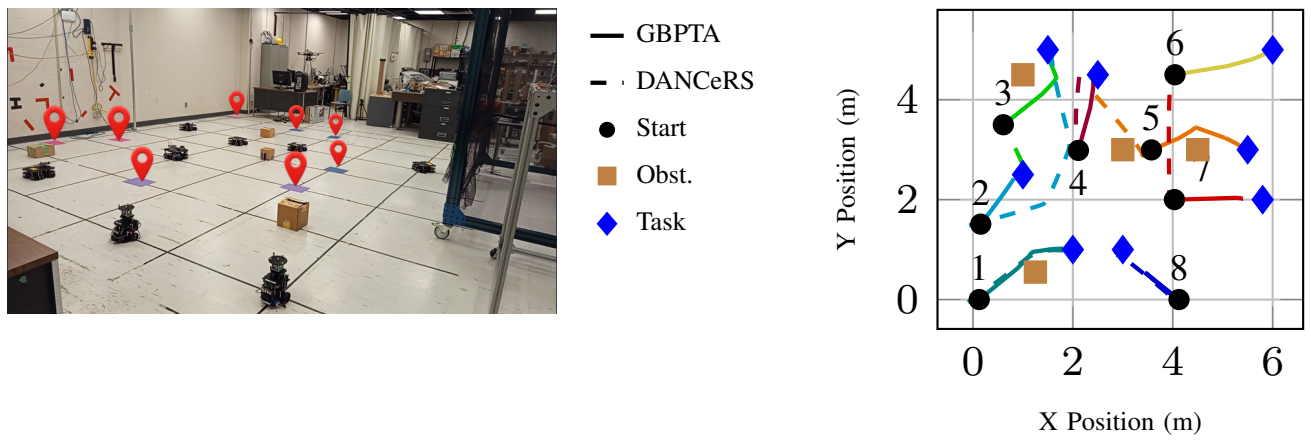
\begin{figure}[H]
\centering

\begin{minipage}[t]{0.41\linewidth}
\vspace{0pt}
    \centering
    \includegraphics[width=\linewidth]{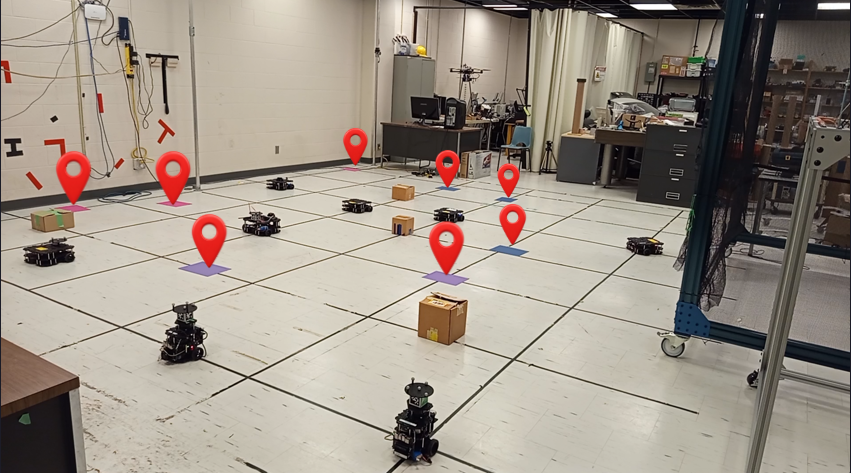}
\end{minipage}%
\hspace{1mm}%
\begin{minipage}[t]{0.15\linewidth}
\vspace{2pt}
\centering
    \setlength{\tabcolsep}{1pt}
    \tiny
    \begin{tabular}{cl}
        \tikz[baseline=-0.5ex]\draw[solid, thick] (0,0) -- (0.22,0); & GBPTA \\[1mm]
        \tikz[baseline=-0.5ex]\draw[dashed, thick] (0,0) -- (0.22,0); & DANCeRS \\[1mm]
        \tikz[baseline=-0.5ex]\filldraw (0.11,0) circle (1.3pt); & Start \\[1mm]
        \tikz[baseline=-0.5ex]\filldraw[brown] (0.05,-0.05) rectangle (0.16,0.06); & Obst. \\[1mm]
        \tikz[baseline=-0.5ex]\filldraw[blue] (0.11,0.07) -- (0.17,0) -- (0.11,-0.07) -- (0.05,0) -- cycle; & Task
    \end{tabular}
\end{minipage}%
\hspace{1mm}%
\begin{minipage}[t]{0.41\linewidth}
\vspace{0pt}
    \centering
    \begin{tikzpicture}
    \begin{axis}[
        xlabel={\tiny X Position (m)},
        ylabel={\tiny Y Position (m)},
        grid=both,
        width=4cm,
        height=4cm,
        axis equal image,
        label style={font=\footnotesize},
        tick label style={font=\footnotesize},
    ]

    \addplot[
        color=teal,
        solid,
        thick,
        forget plot
    ] table[
        x=X Position,
        y=Y Position,
        col sep=comma
    ] {./Files/B06.csv};

    \addplot[
        color=cyan!80!black,
        solid,
        thick,
        forget plot
    ] table[
        x=X Position,
        y expr=\thisrow{Y Position}+1.5,
        col sep=comma
    ] {./Files/B011.csv};

    \addplot[
        color=red!80!black,
        solid,
        thick,
        forget plot
    ] table[
        x expr=\thisrow{X Position}+4,
        y expr=\thisrow{Y Position}+2.0,
        col sep=comma
    ] {./Files/B03.csv};

    \addplot[
        color=orange!90!black,
        solid,
        thick,
        forget plot
    ] table[
        x expr=\thisrow{X Position}+3.5,
        y expr=\thisrow{Y Position}+3.0,
        col sep=comma
    ] {./Files/W04.csv};

    \addplot[
        color=blue!80!black,
        solid,
        thick,
        forget plot
    ] table[
        x expr=\thisrow{X Position}+4.0,
        y=Y Position,
        col sep=comma
    ] {./Files/B01.csv};

    \addplot[
        color=purple!80!black,
        solid,
        thick,
        forget plot
    ] table[
        x expr=\thisrow{X Position}+2.0,
        y expr=\thisrow{Y Position}+3,
        col sep=comma
    ] {./Files/W09.csv};

    \addplot[
        color=green!80!black,
        solid,
        thick,
        forget plot
    ] table[
        x expr=\thisrow{X Position}+0.5,
        y expr=\thisrow{Y Position}+3.5,
        col sep=comma
    ] {./Files/B02.csv};

    \addplot[
        color=yellow!80!black,
        solid,
        thick,
        forget plot
    ] table[
        x expr=\thisrow{X Position}+4,
        y expr=\thisrow{Y Position}+4.5,
        col sep=comma
    ] {./Files/W05.csv};

    \addplot[
        color=teal,
        dashed,
        thick,
        forget plot
    ] table[
        x=X Position,
        y=Y Position,
        col sep=comma
    ] {./Files/B06_video.csv};

    \addplot[
        color=cyan!80!black,
        dashed,
        thick,
        forget plot
    ] table[
        x=X Position,
        y=Y Position,
        col sep=comma
    ] {./Files/B011_video.csv};

    \addplot[
        color=red!80!black,
        dashed,
        thick,
        forget plot
    ] table[
        x=X Position,
        y=Y Position,
        col sep=comma
    ] {./Files/B03_video.csv};

    \addplot[
        color=orange!90!black,
        dashed,
        thick,
        forget plot
    ] table[
        x=X Position,
        y=Y Position,
        col sep=comma
    ] {./Files/W04_video.csv};

    \addplot[
        color=blue!80!black,
        dashed,
        thick,
        forget plot
    ] table[
        x=X Position,
        y=Y Position,
        col sep=comma
    ] {./Files/B01_video.csv};

    \addplot[
        color=purple!80!black,
        dashed,
        thick,
        forget plot
    ] table[
        x=X Position,
        y=Y Position,
        col sep=comma
    ] {./Files/W09_video.csv};

    \addplot[
        color=green!80!black,
        dashed,
        thick,
        forget plot
    ] table[
        x=X Position,
        y=Y Position,
        col sep=comma
    ] {./Files/B02_video.csv};

    \addplot[
        color=yellow!80!black,
        dashed,
        thick,
        forget plot
    ] table[
        x=X Position,
        y=Y Position,
        col sep=comma
    ] {./Files/W05_video.csv};

    \addplot[
        only marks,
        mark=*,
        mark size=1.8pt,
        color=black,
        forget plot
    ] table[
        x=X Position,
        y=Y Position,
        col sep=comma,
        restrict expr to domain={\coordindex}{0:0}
    ] {./Files/B06.csv};

    \addplot[
        only marks,
        mark=*,
        mark size=1.8pt,
        color=black,
        forget plot
    ] table[
        x=X Position,
        y expr=\thisrow{Y Position}+1.5,
        col sep=comma,
        restrict expr to domain={\coordindex}{0:0}
    ] {./Files/B011.csv};

    \addplot[
        only marks,
        mark=*,
        mark size=1.8pt,
        color=black,
        forget plot
    ] table[
        x expr=\thisrow{X Position}+4,
        y expr=\thisrow{Y Position}+2.0,
        col sep=comma,
        restrict expr to domain={\coordindex}{0:0}
    ] {./Files/B03.csv};

    \addplot[
        only marks,
        mark=*,
        mark size=1.8pt,
        color=black,
        forget plot
    ] table[
        x expr=\thisrow{X Position}+3.5,
        y expr=\thisrow{Y Position}+3.0,
        col sep=comma,
        restrict expr to domain={\coordindex}{0:0}
    ] {./Files/W04.csv};

    \addplot[
        only marks,
        mark=*,
        mark size=1.8pt,
        color=black,
        forget plot
    ] table[
        x expr=\thisrow{X Position}+4.0,
        y=Y Position,
        col sep=comma,
        restrict expr to domain={\coordindex}{0:0}
    ] {./Files/B01.csv};

    \addplot[
        only marks,
        mark=*,
        mark size=1.8pt,
        color=black,
        forget plot
    ] table[
        x expr=\thisrow{X Position}+2.0,
        y expr=\thisrow{Y Position}+3,
        col sep=comma,
        restrict expr to domain={\coordindex}{0:0}
    ] {./Files/W09.csv};

    \addplot[
        only marks,
        mark=*,
        mark size=1.8pt,
        color=black,
        forget plot
    ] table[
        x expr=\thisrow{X Position}+0.5,
        y expr=\thisrow{Y Position}+3.5,
        col sep=comma,
        restrict expr to domain={\coordindex}{0:0}
    ] {./Files/B02.csv};

    \addplot[
        only marks,
        mark=*,
        mark size=1.8pt,
        color=black,
        forget plot
    ] table[
        x expr=\thisrow{X Position}+4,
        y expr=\thisrow{Y Position}+4.5,
        col sep=comma,
        restrict expr to domain={\coordindex}{0:0}
    ] {./Files/W05.csv};

    \addplot[
        only marks,
        mark=none,
        nodes near coords={1},
        every node near coord/.append style={
            font=\scriptsize,
            text=black,
            anchor=center,
            xshift=0pt,
            yshift=6pt
        },
        forget plot
    ] table[
        x=X Position,
        y=Y Position,
        col sep=comma,
        restrict expr to domain={\coordindex}{0:0}
    ] {./Files/B06.csv};

    \addplot[
        only marks,
        mark=none,
        nodes near coords={2},
        every node near coord/.append style={
            font=\scriptsize,
            text=black,
            anchor=center,
            xshift=0pt,
            yshift=6pt
        },
        forget plot
    ] table[
        x=X Position,
        y expr=\thisrow{Y Position}+1.5,
        col sep=comma,
        restrict expr to domain={\coordindex}{0:0}
    ] {./Files/B011.csv};

    \addplot[
        only marks,
        mark=none,
        nodes near coords={7},
        every node near coord/.append style={
            font=\scriptsize,
            text=black,
            anchor=south west,
            xshift=0.01pt,
            yshift=0.01pt
        },
        forget plot
    ] table[
        x expr=\thisrow{X Position}+4,
        y expr=\thisrow{Y Position}+2.0,
        col sep=comma,
        restrict expr to domain={\coordindex}{0:0}
    ] {./Files/B03.csv};

    \addplot[
        only marks,
        mark=none,
        nodes near coords={5},
        every node near coord/.append style={
            font=\scriptsize,
            text=black,
            anchor=center,
            xshift=0pt,
            yshift=6pt
        },
        forget plot
    ] table[
        x expr=\thisrow{X Position}+3.5,
        y expr=\thisrow{Y Position}+3.0,
        col sep=comma,
        restrict expr to domain={\coordindex}{0:0}
    ] {./Files/W04.csv};

    \addplot[
        only marks,
        mark=none,
        nodes near coords={8},
        every node near coord/.append style={
            font=\scriptsize,
            text=black,
            anchor=center,
            xshift=0pt,
            yshift=6pt
        },
        forget plot
    ] table[
        x expr=\thisrow{X Position}+4.0,
        y=Y Position,
        col sep=comma,
        restrict expr to domain={\coordindex}{0:0}
    ] {./Files/B01.csv};

    \addplot[
        only marks,
        mark=none,
        nodes near coords={4},
        every node near coord/.append style={
            font=\scriptsize,
            text=black,
            anchor=center,
            xshift=0pt,
            yshift=-6pt
        },
        forget plot
    ] table[
        x expr=\thisrow{X Position}+2.0,
        y expr=\thisrow{Y Position}+3,
        col sep=comma,
        restrict expr to domain={\coordindex}{0:0}
    ] {./Files/W09.csv};

    \addplot[
        only marks,
        mark=none,
        nodes near coords={3},
        every node near coord/.append style={
            font=\scriptsize,
            text=black,
            anchor=center,
            xshift=0pt,
            yshift=6pt
        },
        forget plot
    ] table[
        x expr=\thisrow{X Position}+0.5,
        y expr=\thisrow{Y Position}+3.5,
        col sep=comma,
        restrict expr to domain={\coordindex}{0:0}
    ] {./Files/B02.csv};

    \addplot[
        only marks,
        mark=none,
        nodes near coords={6},
        every node near coord/.append style={
            font=\scriptsize,
            text=black,
            anchor=center,
            xshift=0pt,
            yshift=6pt
        },
        forget plot
    ] table[
        x expr=\thisrow{X Position}+4,
        y expr=\thisrow{Y Position}+4.5,
        col sep=comma,
        restrict expr to domain={\coordindex}{0:0}
    ] {./Files/W05.csv};

    \addplot[
        only marks,
        mark=square*,
        mark size=2pt,
        color=brown!100,
        forget plot
    ] coordinates {
        (1.25,0.55)
        (4.5,3)
        (3,3)
        (1,4.5)
    };

    \addplot[
        only marks,
        mark=diamond*,
        mark size=2.5pt,
        color=blue,
        forget plot
    ] coordinates {
        (2,1)
        (1,2.5)
        (2.5,4.5)
        (5.5,3)
        (5.8,2)
        (3,1)
        (1.5,5)
        (6,5)
    };

    \end{axis}
    \end{tikzpicture}
\end{minipage}

\caption{Real-world performance of GBPTA. Left: physical environment. Right: resulting trajectories (solid: GBPTA, dashed: DANCeRS), with black circles marking initial poses. Tasks are shown as pink/blue squares in the scene and diamonds in the plot, while brown squares indicate obstacles. GBPTA achieves distributed one-to-one task assignment and collision-free navigation. While GBPTA achieves one-to-one task assignment and completes all tasks, DANCeRS fails to do so. Video: \href{https://gbpta.github.io/demo/\#experiments}{https://gbpta.github.io/demo/\#experiments}}

\label{fig:hw}

\end{figure}

To validate GBPTA's real-world applicability and compare it with DANCeRS, we implemented an 8-vs.-8 scenario in which the robots navigate using noisy odometry data, assuming that only their initial positions are known, in the presence of obstacles represented by brown squares. GBPTA yields a near-optimal assignment. Although the tasks are positioned such that multiple robots may prefer the same task, GBPTA is able to achieve a one-to-one assignment. As shown in Fig.~\ref{fig:hw}, starting from their initial positions (black circles), the robots successfully coordinate their trajectories to intercept their assigned tasks, shown by blue diamonds, without colliding with obstacles. 
This demonstrates the framework's robustness to sensor noise and asynchronous communication.
The robots reach their assigned tasks within 63 seconds; however, DANCeRS is unable to achieve a one-to-one assignment, with only four tasks completed within the same time period. Using DANCeRS, Robot 3 moves to its closest task, forcing Robot 2 to travel a longer distance to reach another task. However, this task has already been completed by Robot 5.

\section{Conclusion}\label{sec:conclusion}
This paper presented GBPTA, a Gaussian Belief Propagation framework for distributed one-to-one multi-robot task allocation. Formulated as an end-to-end differentiable factor graph, GBPTA handles measurement uncertainty and scales effectively across varying robot-task densities.
We demonstrated the convergence of the algorithm through various experiments. 
Evaluations in \gls{pe} and \gls{MRPD} scenarios, through both simulations and ROS2-based hardware trials, show that GBPTA outperforms existing distributed baselines and achieves near-optimal performance within 3\% of centralized methods. 
Future work will explore integrating graph neural networks with GBP. %

\small
\bibliographystyle{IEEEtran}
\bibliography{main,IEEEabrv}

\begin{thebibliography}{10}
\providecommand{\url}[1]{#1}
\csname url@samestyle\endcsname
\providecommand{\newblock}{\relax}
\providecommand{\bibinfo}[2]{#2}
\providecommand{\BIBentrySTDinterwordspacing}{\spaceskip=0pt\relax}
\providecommand{\BIBentryALTinterwordstretchfactor}{4}
\providecommand{\BIBentryALTinterwordspacing}{\spaceskip=\fontdimen2\font plus
\BIBentryALTinterwordstretchfactor\fontdimen3\font minus \fontdimen4\font\relax}
\providecommand{\BIBforeignlanguage}[2]{{%
\expandafter\ifx\csname l@#1\endcsname\relax
\typeout{** WARNING: IEEEtran.bst: No hyphenation pattern has been}%
\typeout{** loaded for the language `#1'. Using the pattern for}%
\typeout{** the default language instead.}%
\else
\language=\csname l@#1\endcsname
\fi
#2}}
\providecommand{\BIBdecl}{\relax}
\BIBdecl

\bibitem{yang2023large}
H.~Yang, P.~Ge, J.~Cao, Y.~Yang, and Y.~Liu, ``Large scale pursuit-evasion under collision avoidance using deep reinforcement learning,'' in \emph{Proc. IEEE/RSJ Int. Conf. Intell. Robots Syst. (IROS)}, 2023, pp. 2232--2239.

\bibitem{hooks2020alphred}
J.~Hooks, M.~S. Ahn, J.~Yu, X.~Zhang, T.~Zhu, H.~Chae, and D.~Hong, ``{ALPHRED}: A multi-modal operations quadruped robot for package delivery applications,'' \emph{IEEE Robot. Autom. Lett.}, vol.~5, no.~4, pp. 5409--5416, 2020.

\bibitem{choudhury2022dynamic}
S.~Choudhury, J.~K. Gupta, M.~J. Kochenderfer, D.~Sadigh, and J.~Bohg, ``Dynamic multi-robot task allocation under uncertainty and temporal constraints,'' \emph{Auton. Robot.}, vol.~46, no.~1, pp. 231--247, 2022.

\bibitem{chen2024scalable}
Y.~Chen, J.~Arkin, Y.~Zhang, N.~Roy, and C.~Fan, ``Scalable multi-robot collaboration with large language models: Centralized or decentralized systems?'' in \emph{Proc. IEEE Int. Conf. Robot. Autom. (ICRA)}, 2024, pp. 4311--4317.

\bibitem{futuremapping2}
A.~J. Davison and J.~Ortiz, ``{FutureMapping 2: Gaussian Belief Propagation for Spatial AI},'' 2022.

\bibitem{patwardhan2026dancers}
A.~Patwardhan and A.~J. Davison, ``{DANCeRS}: A distributed algorithm for negotiating consensus in robot swarms,'' in \emph{IEEE Int. Conf. Robot. Autom.}, 2026.

\bibitem{patwardhan2024exploration}
------, ``A distributed multi-robot framework for exploration, information acquisition and consensus,'' in \emph{IEEE Int. Conf. Robot. Autom.}, 2024, pp. 12\,062--12\,068.

\bibitem{feng2020overview}
Z.~Feng, G.~Hu, Y.~Sun, and J.~Soon, ``An overview of collaborative robotic manipulation in multi-robot systems,'' \emph{Annu. Rev. Control}, vol.~49, pp. 113--127, 2020.

\bibitem{kuhn1955hungarian}
H.~W. Kuhn, ``The {Hungarian} method for the assignment problem,'' \emph{Nav. Res. Logist. Q.}, vol.~2, no. 1--2, pp. 83--97, 1955.

\bibitem{lu2024parallel}
W.~Lu, W.~Gao, B.~Liu, W.~Niu, X.~Peng, Z.~Yang, and Y.~Song, ``Parallel dual adaptive genetic algorithm: A method for satellite constellation task assignment in time-sensitive target tracking,'' \emph{Adv. Space Res.}, vol.~74, no.~10, pp. 5192--5213, 2024.

\bibitem{chen2023hybrid}
S.~Chen, T.~X. Lin, S.~Al-Abri, R.~C. Arkin, and F.~Zhang, ``Hybrid {SUSD}-based task allocation for heterogeneous multi-robot teams,'' in \emph{Proc. IEEE Int. Conf. Robot. Autom. (ICRA)}, 2023, pp. 1400--1406.

\bibitem{osooli2023multi}
H.~Osooli, P.~Robinette, K.~Jerath, and S.~R. Ahmadzadeh, ``A multi-robot task assignment framework for search and rescue with heterogeneous teams,'' \emph{arXiv:2309.12589 [cs.RO]}, 2023.

\bibitem{suresh2024greedy}
K.~Suresh, A.~Rauniyar, M.~Corah, and S.~Scherer, ``Greedy perspectives: Multi-drone view planning for collaborative perception in cluttered environments,'' in \emph{Proc. IEEE/RSJ Int. Conf. Intell. Robots Syst.}, 2024, pp. 10\,990--10\,997.

\bibitem{chopra2017distributed}
S.~Chopra, G.~Notarstefano, M.~Rice, and M.~Egerstedt, ``A distributed version of the {Hungarian} method for multi-robot assignment,'' \emph{IEEE Trans. Robot.}, vol.~33, no.~4, pp. 932--947, 2017.

\bibitem{choi2009consensus}
H.-L. Choi, L.~Brunet, and J.~P. How, ``Consensus-based decentralized auctions for robust task allocation,'' \emph{IEEE Trans. Robot.}, vol.~25, no.~4, pp. 912--926, 2009.

\bibitem{neal2011distributed}
S.~Boyd, N.~Parikh, E.~Chu, B.~Peleato, and J.~Eckstein, ``Distributed optimization and statistical learning via the alternating direction method of multipliers,'' \emph{Found. Trends Mach. Learn.}, vol.~3, no.~1, pp. 1--122, 2011.

\bibitem{li2023double}
B.~Li and H.~Ma, ``Double-deck multi-agent pickup and delivery: Multi-robot rearrangement in large-scale warehouses,'' \emph{IEEE Robot. Autom. Lett.}, vol.~8, no.~6, pp. 3701--3708, 2023.

\bibitem{camisa2022multi}
A.~Camisa, A.~Testa, and G.~Notarstefano, ``Multi-robot pickup and delivery via distributed resource allocation,'' \emph{IEEE Trans. Robot.}, vol.~39, no.~2, pp. 1106--1118, 2022.

\bibitem{bai2022group}
X.~Bai, A.~Fielbaum, M.~Kronm\"{u}ller, L.~Knoedler, and J.~Alonso-Mora, ``Group-based distributed auction algorithms for multi-robot task assignment,'' \emph{IEEE Trans. Autom. Sci. Eng.}, vol.~20, no.~2, pp. 1292--1303, 2022.

\bibitem{peng2024graph}
J.~Peng, H.~Viswanath, and A.~Bera, ``Graph-based decentralized task allocation for multi-robot target localization,'' \emph{IEEE Robot. Autom. Lett.}, vol.~9, no.~11, pp. 10\,676--10\,683, 2024.

\bibitem{chung2011search}
T.~H. Chung, G.~A. Hollinger, and V.~Isler, ``Search and pursuit-evasion in mobile robotics: A survey,'' \emph{Auton. Robots}, vol.~31, no.~4, pp. 299--316, 2011.

\bibitem{bayati2008max}
M.~Bayati, D.~Shah, and M.~Sharma, ``Max-product for maximum weight matching: Convergence, correctness, and {LP} duality,'' \emph{IEEE Trans. Inf. Theory}, vol.~54, no.~3, pp. 1241--1251, 2008.

\bibitem{huang2007loopy}
B.~Huang and T.~Jebara, ``Loopy belief propagation for bipartite maximum weight $b$-matching,'' in \emph{Proc. Int. Conf. Artif. Intell. Stat. (AISTATS)}, 2007, pp. 195--202.

\bibitem{murai2023robot}
R.~Murai, J.~Ortiz, S.~Saeedi, P.~H.~J. Kelly, and A.~J. Davison, ``A robot web for distributed many-device localization,'' \emph{IEEE Trans. Robot.}, vol.~40, pp. 121--138, 2023.

\bibitem{patwardhan2022distributing}
A.~Patwardhan, R.~Murai, and A.~J. Davison, ``Distributing collaborative multi-robot planning with {Gaussian} belief propagation,'' \emph{IEEE Robot. Autom. Lett.}, vol.~8, no.~2, pp. 552--559, 2022.

\bibitem{bishop2006pattern}
C.~M. Bishop, \emph{Pattern Recognition and Machine Learning}.\hskip 1em plus 0.5em minus 0.4em\relax Springer, 2006.

\bibitem{dellaert2017factor}
F.~Dellaert and M.~Kaess, \emph{Factor Graphs for Robot Perception}.\hskip 1em plus 0.5em minus 0.4em\relax Now Publishers Inc., 2017, vol.~6, no. 1-2.

\bibitem{smith1990estimating}
R.~Smith, M.~Self, and P.~Cheeseman, ``Estimating uncertain spatial relationships in robotics,'' in \emph{Autonomous Robot Vehicles}, I.~J. Cox and G.~T. Wilfong, Eds.\hskip 1em plus 0.5em minus 0.4em\relax Springer, 1990, pp. 167--193.

\bibitem{pygame}
{Pygame Developers}, ``Pygame,'' [Online]. Available: \url{https://www.pygame.org}, accessed: Nov. 23, 2025.

\bibitem{parikh2011admm}
N.~Parikh, E.~Chu, B.~Peleato, and J.~Eckstein, ``Distributed optimization and statistical learning via the alternating direction method of multipliers,'' \emph{Found. Trends Mach. Learn.}, vol.~3, no.~1, pp. 1--122, 2011.

\bibitem{otte2017multi}
M.~Otte, M.~Kuhlman, and D.~Sofge, ``Multi-robot task allocation with auctions in harsh communication environments,'' in \emph{Proc. IEEE Int. Symp. Multi-Robot Multi-Agent Syst. (MRS)}, 2017, pp. 32--39.

\bibitem{pinedo1992scheduling}
M.~Pinedo and K.~Hadavi, ``Scheduling: Theory, algorithms and systems development,'' in \emph{Proc. Oper. Res. 1991}.\hskip 1em plus 0.5em minus 0.4em\relax Springer, 1992, pp. 35--42.

\bibitem{yates2026belief}
T.~Yates, Y.~Cheng, I.~Alzugaray, D.~Akarca, P.~A.~M. Mediano, and A.~J. Davison, ``Belief propagation converges to {Gaussian} distributions in sparsely-connected factor graphs,'' in \emph{Proc. Int. Conf. Mach. Learn. (ICML)}, 2026.

\bibitem{bertsekas1981new}
D.~P. Bertsekas, ``A new algorithm for the assignment problem,'' \emph{Mathematical programming}, vol.~21, no.~1, pp. 152--171, 1981.

\end{thebibliography}

\end{document}